\documentclass{article}

    \PassOptionsToPackage{numbers, compress}{natbib}

\usepackage[eandd, final]{neurips_2026}

\usepackage[utf8]{inputenc} 
\usepackage[T1]{fontenc}    
\usepackage{hyperref}       
\usepackage{url}            
\usepackage{booktabs}       
\usepackage{amsfonts}       
\usepackage{nicefrac}       
\usepackage{microtype}      
\usepackage{xcolor}         
\usepackage{multirow}
\usepackage{graphicx}
\usepackage{booktabs}
\usepackage{multirow}
\usepackage{makecell}
\usepackage[table]{xcolor}
\definecolor{avggray}{gray}{0.93}
\usepackage{amsmath} 
\usepackage{algorithm}
\usepackage{algpseudocode}
\usepackage{subcaption}

\title{MLLM-Edit: Benchmarking Image Forgery Detection and Localization under MLLM-based Editing}

\author{
\textbf{Zeqin Yu\textsuperscript{\rm 1,2}} \
\textbf{Ye Tian\textsuperscript{\rm 1}} \
\textbf{Jian Zhang\textsuperscript{\rm 3}} \
\textbf{Jiangqun Ni\textsuperscript{\rm 1}\thanks{Corresponding author.}} \
\textbf{Lanyun Zhu\textsuperscript{\rm 4}} 
\textbf{Alex Kot\textsuperscript{\rm 5}} \
\textbf{Xudong Jiang\textsuperscript{\rm 2}} \\
\textsuperscript{\rm 1}Sun Yat-sen University \
\textsuperscript{\rm 2}Nanyang Technological University \\
\textsuperscript{\rm 3}Guangzhou University \
\textsuperscript{\rm 4}Tongji University \
\textsuperscript{\rm 5}Shenzhen MSU-BIT University
}

\begin{document}

\maketitle

\begin{abstract}
Multimodal large language models (MLLMs) enable prompt-driven image editing, introducing a new challenge for image forgery detection and localization (IFDL). Unlike traditional or mask-guided editing, MLLM-based editing may re-synthesize both tampered and non-tampered regions, weakening the correspondence between tampering regions and pixel-level forensic discrepancies. To study this emerging paradigm, we introduce MLLM-Edit, a large-scale benchmark comprising over 240k tampered images with image-level and pixel-level annotations.
MLLM-Edit is constructed through a structured pipeline that combines diverse real-image collection, human-like prompt design, multi-source MLLM-based editing, and semi-automatic mask annotation. Specifically, we collect natural and text images from 30 sources, formulate prompts with target content, tampering type, and consistency constraints, generate forgeries using 18 representative open-source and closed-source MLLM-based editors, and obtain pixel-level tampering masks through a semi-automatic annotation pipeline. We further establish four evaluation protocols covering traditional editing, mask-guided editing, fully synthetic generation, and MLLM-based editing. Experiments show that existing IFDL methods degrade substantially on MLLM-based forgeries, especially in pixel-level localization, highlighting the need for dedicated benchmarks and methods.
The project page is available at \url{https://github.com/ZeqinYu/MLLM-Edit}.
\end{abstract}

\section{Introduction}
With the rapid development of image editing software and deep generative models~\cite{rombach2022high,zhang2023text}, modifying visual content has become increasingly accessible and realistic.
When misused, such technologies facilitate the creation of forged images with minimal effort, raising concerns about the reliability of visual content.
To address this challenge, Image Forgery Detection and Localization (IFDL) aims to determine whether an image has been tampered with and to precisely localize manipulated regions.

\begin{figure}[!t]
\centering
\includegraphics[width=0.998\textwidth]{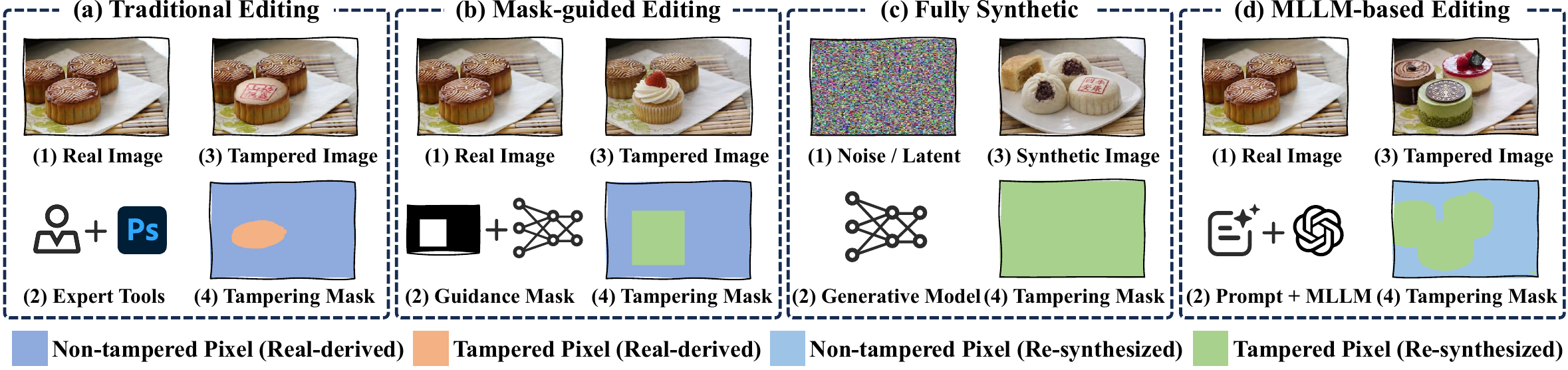}
\caption{
Overview of image editing paradigms for generating tampered images.
(a)~Traditional editing locally modifies real images using expert tools, where both tampered and non-tampered pixels are largely real-image-derived.
(b)~Mask-guided editing re-synthesizes mask-specified regions while preserving the remaining content.
(c)~Fully synthetic generation produces entire images from noise or latent variables, where all pixels are re-synthesized.
(d)~MLLM-based editing performs prompt-driven semantic modifications on real images and may re-synthesize both tampered and non-tampered regions.
Colors schematically distinguish tampered and non-tampered regions, as well as real-image-derived and re-synthesized pixels.
}
\label{fig:pre-task}
\end{figure}

Conventional IFDL settings primarily focus on traditional editing-based forgeries~\cite{dong2022mvss,li2021image,ZhuangDFCN,ZhuangReloc,guillaro2023trufor,yu2024diffforensics,li2024unionformer,li_GeneralizableRobustImage_2025a,yu2025reinforced,zhu2025mesoscopic,yao2025dense,xufakeshield,huang2025sida,li2025toward,kong2025pixel,Dong2013,kwon2022learning,kniaz2019point,novozamsky2020imd2020,wu2021iid,dang2020detection}, where image content is typically modified by experts using image editing tools (e.g., Photoshop) through operations such as copy-move, splicing, or local retouching.
These manipulations are usually confined to specific regions, and the resulting image remains largely composed of real-image-derived pixels. Non-tampered areas are mostly preserved from the input image, while tampered areas are either modified from the input image (e.g., copy-move or retouching) or sourced from other real images (e.g., splicing), as illustrated in Fig.~\ref{fig:pre-task}(a).
As a result, tampered and non-tampered areas often exhibit noticeable pixel-level discrepancies, such as texture inconsistencies, boundary artifacts, or statistical deviations, forming distinguishable spatial patterns.
These local discrepancies have therefore served as important forensic cues for existing IFDL methods to detect and localize tampered regions.

However, the emergence of deep generative models~\cite{wang2022detecting,wang2022tampered,jia2023autosplice,guillaro2023trufor,qu2025revisiting,zhu2023genimage,zhong2023rich} has changed the way forged images are created, giving rise to generation-based editing paradigms such as mask-guided editing and fully synthetic generation.
In mask-guided editing~\cite{wang2022detecting,wang2022tampered,jia2023autosplice,guillaro2023trufor,qu2025revisiting}, a guidance mask specifies the target regions to be re-synthesized by generative models, while the remaining regions are largely preserved, as illustrated in Fig.~\ref{fig:pre-task}(b). 
In this setting, tampered regions correspond to re-synthesized pixels, whereas non-tampered regions mostly retain their original visual content. 
Although discrepancies between these regions may still exist, the re-synthesized content is often visually coherent with its surroundings, making local inconsistency cues less explicit than in traditional editing.
Fully synthetic generation~\cite{zhu2023genimage,zhong2023rich} further alters the image formation process by synthesizing entire images from noise or latent variables, where all pixels are generated by the generative model, as illustrated in Fig.~\ref{fig:pre-task}(c).
Unlike mask-guided editing, this paradigm does not start from a given real image or preserve original content while modifying only specified regions, making it less representative of controllable, localized image tampering.

More recently, multimodal large language models (MLLMs)~\cite{wu2025qwen,wu2025omnigen2,flux2_klein_9b_2025,team2025longcat,glm_image_2026,gpt_image,grok_image,gemini_3_pro_image_2025} have enabled a new editing paradigm in which representative models (e.g., ChatGPT~\cite{gpt_image}, Qwen~\cite{wu2025qwen}) perform semantic modifications on real images through natural-language prompts.
Unlike mask-guided editing, which restricts re-synthesis to mask-specified regions, MLLM-based editing can infer editing intentions from textual prompts and modify image content at the semantic level.
Meanwhile, unlike fully synthetic generation, it is conditioned on a given real image and therefore better preserves the original scene structure.
However, to maintain global visual consistency, MLLM-based editing may involve holistic re-rendering, which can re-synthesize not only semantically modified regions but also regions whose semantics remain unchanged, as illustrated in Fig.~\ref{fig:pre-task}(d).
As a result, both tampered and non-tampered regions may exhibit similar re-synthesized characteristics, reducing the distinguishability of their pixel origins and weakening the correspondence between semantic manipulation and pixel-level discrepancies.
Consequently, traditional local inconsistency cues become less reliable under this new editing paradigm.
Despite this emerging challenge, existing IFDL datasets and evaluation protocols still largely focus on traditional editing or mask-guided editing, leaving MLLM-based editing underexplored. 
As a result, it remains unclear whether current IFDL methods can generalize to this new editing paradigm.

To systematically investigate this problem, we construct MLLM-Edit, a large-scale benchmark containing over 240k tampered images for IFDL under MLLM-based editing.
MLLM-Edit is built through a structured pipeline that integrates diverse real-image collection, human-like prompt design, multi-source MLLM-based editing, and semi-automatic mask annotation.
Specifically, we collect diverse real images covering both natural images and text images, where natural images are collected from 10 sources and text images are collected from 20 sources with different acquisition types.
To approximate realistic tampering intentions, we design a structured human-like prompt formulation that specifies the target content, tampering type (insertion, removal, and replacement), and consistency constraints.
Using these prompts, we generate forgeries with 18 representative open-source and closed-source MLLM-based editors, capturing a wide range of editing behaviors and model-specific characteristics.
To support pixel-level localization, each tampered image is associated with its corresponding original image and pixel-level tampering annotation, obtained through a semi-automatic annotation pipeline that addresses the re-rendering and geometric variations introduced by MLLM-based editing.
Based on MLLM-Edit, we establish four evaluation protocols covering traditional editing, mask-guided editing, fully synthetic generation, and MLLM-based editing, and evaluate representative forensic methods under these protocols.
Experimental results show that existing IFDL methods suffer from significant performance degradation on MLLM-based forgeries, especially for pixel-level localization.
This indicates that MLLM-based editing weakens region-level forensic trace discrepancies between tampered and non-tampered regions, posing a new challenge to current IFDL methods.
Our contributions are summarized as follows:
\begin{itemize}
    \item We systematically analyze the emerging challenge posed by MLLM-based editing for IFDL. Compared with traditional and mask-guided editing, MLLM-based editing may re-render both tampered regions and surrounding non-tampered regions, thereby reducing the discriminability of region-level forensic traces that existing methods typically rely on.

    \item We construct MLLM-Edit, a large-scale benchmark containing over 240k tampered images for IFDL under MLLM-based editing. MLLM-Edit covers diverse natural and text images from 30 sources, three tampering types, and forgeries generated by 18 open-source and closed-source MLLM-based editors. To support pixel-level localization, we provide tampering masks annotated through a semi-automatic pipeline with alignment, refinement, and human verification.

    \item We establish four evaluation protocols spanning traditional editing, mask-guided editing, fully synthetic generation, and MLLM-based editing, and evaluate representative forensic methods across these paradigms. The results reveal significant performance degradation under MLLM-based editing, especially for pixel-level localization, establishing MLLM-Edit as a challenging benchmark for future forensic research.
\end{itemize}

\begin{table*}[t]
\small
\centering
\setlength\tabcolsep{0.75mm}
\caption{
Comparison of existing IFDL datasets under different editing paradigms.
Pixel Origin (N/T) reports the pixel origins of non-tampered/tampered regions, and Scale (R/T) reports the numbers of real/tampered images.
R-D and R-S denote real-image-derived and re-synthesized pixels, respectively.
Sources denotes the number of editing or generation sources, Annotation denotes annotation level, and ``--'' denotes unavailable or not applicable.}
\label{tab:dataset}
\resizebox{\textwidth}{!}{
\begin{tabular}{llcccccc}
\toprule
\textbf{Editing Paradigm} 
& \textbf{Dataset} 
& \textbf{Image Type} 
& \textbf{\#Sources} 
& \textbf{Pixel Origin (N/T)} 
& \textbf{Scale (R/T)} 
& \textbf{Annotation} 
& \textbf{Year} \\
\midrule
\multirow{5}{*}{Traditional Editing}
& CASIAv1~\cite{dong2013casia}         & Natural & -- & R-D/R-D & 0.80k/0.92k & Pixel/Image  & 2013 \\
& IMD20~\cite{novozamsky2020imd2020}       & Natural & -- & R-D/R-D & 0.41k/2.01k & Pixel/Image  & 2020 \\
& STFD~\cite{yu2023learning}          & Text    & -- & R-D/R-D & --/4.09k & Pixel & 2023 \\
& DocTamper~\cite{qu2023towards} & Text    & -- & R-D/R-D & --/170k & Pixel & 2023 \\
& FSTS~\cite{yutoward}          & Text    & -- & R-D/R-D & --/294k & Pixel & 2025 \\
\midrule

\multirow{5}{*}{Mask-guided Editing}
& TIC13~\cite{wang2022detecting}      & Text    & 1 & R-D/R-S & --/0.23k & Pixel & 2022 \\
& T-SROIE~\cite{wang2022tampered}    & Text    & 1 & R-D/R-S & --/0.46k & Pixel & 2022 \\
& AutoSplice~\cite{jia2023autosplice} & Natural & 1 & R-D/R-S & 2.27k/3.62k & Pixel/Image  & 2023 \\
& CocoGlide~\cite{guillaro2023trufor}  & Natural & 1 & R-D/R-S & 0.52k/0.52k & Pixel/Image  & 2023 \\
& OSTF~\cite{qu2025revisiting}       & Text    & 8 & R-D/R-S & 2.44k/1.98k & Pixel/Image  & 2025 \\
\midrule

\multirow{2}{*}{Fully Synthetic}
& GenImage~\cite{zhu2023genimage} & Natural & 8  & --/R-S & 1.33M/1.35M & Image & 2023 \\
& AIGCDetect~\cite{zhong2023rich} & Natural & 16  & --/R-S & 72.45k/72.45k & Image & 2023 \\
\midrule

MLLM-based Editing
& MLLM-Edit 
& Natural/Text 
& 18 
& R-S/R-S 
& 240k/240k 
& Pixel/Image 
& 2026 \\
\bottomrule
\end{tabular}
}
\end{table*}

\section{Related Work}

\paragraph{Image Forgery Detection and Localization.}
Early IFDL studies mainly relied on hand-crafted cues, such as noise inconsistencies~\cite{siwei2014exposing}, compression artifacts~\cite{uricchio2017localization}, and color statistics~\cite{fan2015image}, to model local artifacts caused by inconsistent imaging or post-processing histories.
With the development of deep learning, recent methods have shifted from manually designed cue modeling to data-driven representation learning.
Built upon convolutional or transformer-based networks, these methods learn forgery-sensitive representations from training data, often enhanced by designs such as multi-scale supervision~\cite{dong2022mvss,yu2025reinforced}, self-supervised learning~\cite{guillaro2023trufor,yu2024diffforensics}, and multi-view feature fusion~\cite{xufakeshield,huang2025sida,kong2025pixel}.
However, most existing IFDL methods rely on distinguishable forensic inconsistencies between tampered and non-tampered regions. 
Such cues may become less reliable under MLLM-based editing, where both tampered and non-tampered regions may be re-rendered to maintain visual consistency, thereby weakening the forensic discrepancies between them.

\paragraph{Tampered Image Datasets.}
As forgery creation shifts from manual editing to generative editing, reliable tampered image datasets are needed to evaluate whether IFDL methods remain effective under newly emerging forgery patterns.
Early and widely used IFDL datasets are mainly built under traditional editing settings, where tampered images are generated by manually manipulating target regions in real images, while largely preserving non-target regions.
According to differences in visual content, tampering targets, and forensic challenges, these datasets can be broadly categorized into natural image datasets and text image datasets.
Natural image datasets, such as CASIA~\cite{dong2013casia} and IMD2020~\cite{novozamsky2020imd2020}, mainly involve manipulations of common visual elements (e.g., objects, people, animals), while text image datasets, such as STFD~\cite{yu2023learning}, DocTamper~\cite{qu2023towards}, and FSTS~\cite{yutoward}, focus on structured textual content where even minor edits can significantly alter semantic meaning.
With the development of generative models, fully synthetic datasets, such as GenImage~\cite{zhu2023genimage} and AIGCDetect~\cite{zhong2023rich}, have been introduced for real/generated image discrimination, but they generate entire images rather than localized tampered regions.
Mask-guided editing datasets, such as AutoSplice~\cite{jia2023autosplice}, CocoGlide~\cite{guillaro2023trufor}, TIC13~\cite{wang2022detecting}, T-SROIE~\cite{wang2022tampered}, and OSTF~\cite{qu2025revisiting}, further re-synthesize target regions according to explicit masks while largely preserving regions outside the targets, thereby maintaining a relatively clear separation in pixel origins between tampered and non-tampered regions.
However, as summarized in Table~\ref{tab:dataset}, existing datasets do not adequately cover prompt-driven MLLM-based editing, where re-synthesis may extend beyond the semantically modified regions. To address this gap, we introduce MLLM-Edit as a dedicated benchmark for this emerging editing paradigm.

\begin{figure}[!t]
\centering
\includegraphics[width=0.997\textwidth]{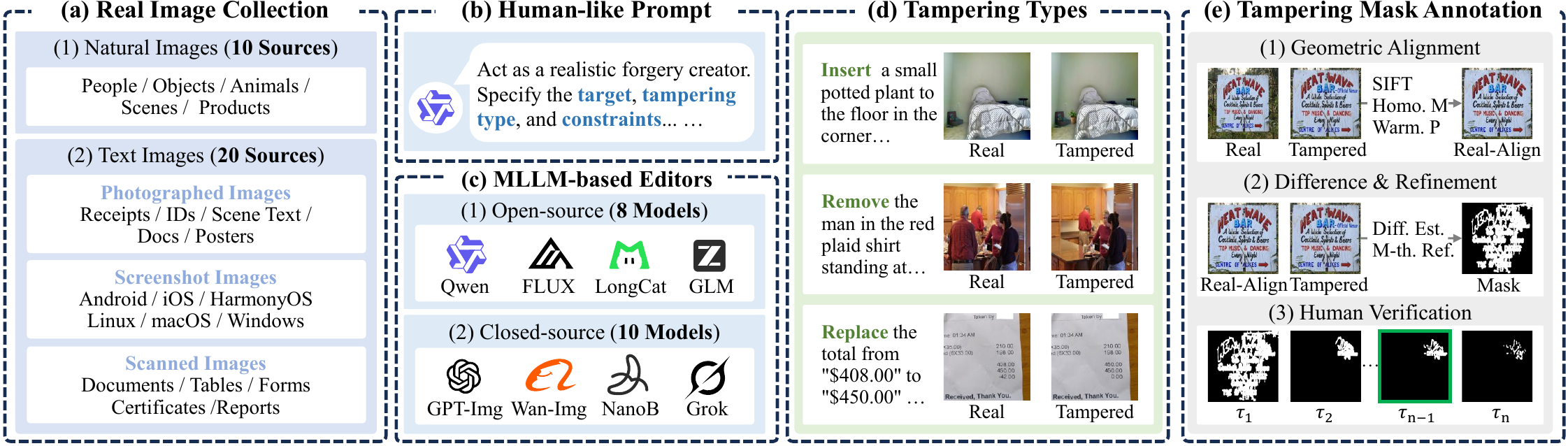}
\caption{
Overview of the MLLM-Edit construction pipeline.
We collect diverse natural and text images, design human-like editing prompts that specify the target, tampering type, and constraints, and use multiple open-source and closed-source MLLM-based editors to generate tampered images.
Pixel-level tampering masks are then obtained through a semi-automatic annotation pipeline with geometric alignment, difference refinement, and human verification.
}
\label{fig:dataset_MLLM}
\end{figure}

\section{MLLM-Edit Dataset}

\subsection{Overview}
To investigate IFDL under MLLM-based editing, we construct \textbf{MLLM-Edit}, a large-scale benchmark built from real images, human-like prompts, and diverse MLLM-based editors.
As shown in Fig.~\ref{fig:dataset_MLLM}, the construction pipeline consists of three stages: real image--prompt preparation, tampered image generation, and tampering mask annotation.
First, we collect natural and text images and generate image-specific prompts using a target--type--constraint formulation, where the tampering type is selected from insertion, removal, and replacement.
Second, we generate tampered images using 18 representative MLLM-based editing models, including 8 open-source and 10 closed-source editors.
Third, we annotate pixel-level tampering masks through geometric alignment, difference estimation, multi-threshold refinement, and human verification.
The benchmark comprises MLLM-Edit-v1 for evaluation across diverse editors and MLLM-Edit-v2 for training with larger subsets from selected open-source editors.
Each sample is associated with its real image, tampered image, editing prompt, model source, image type, tampering type, and annotation.
This design supports evaluation of both image-level detection and pixel-level localization under MLLM-based editing.

\subsection{Real Image and Prompt Preparation}
\subsubsection{Real Image Collection}
To ensure the realism and diversity of MLLM-Edit, we collect real images covering two representative visual content types: natural images and text images, as shown in Fig.~\ref{fig:dataset_MLLM}(a).
These two categories differ in visual structure and potential tampering targets: natural images primarily contain objects, scenes, and spatial relationships, while text images focus on textual content and structured layouts.
\textbf{For natural images}, we collect images from 10 widely used public sources, including ImageNet~\cite{krizhevsky2012imagenet}, COCO~\cite{lin2014microsoft}, FFHQ~\cite{karras2019style}, and LAION~\cite{schuhmann2022laion}, covering diverse content such as people, objects, animals, scenes, and products.
\textbf{For text images}, we collect samples from 20 sources and categorize them into three acquisition types to capture diverse visual characteristics:
(i)~Photographed images~\cite{sun2021spatial,baidu_aistudio_dataset} include receipts, identity documents, scene text images, documents, and posters, often exhibiting perspective distortion and uneven illumination;
(ii)~Screenshot images~\cite{wuatlas,chai2025amex} are collected from different operating systems and devices (e.g., Android, iOS, HarmonyOS, Linux, macOS, and Windows), typically featuring clean layouts, sharp text boundaries, and interface-specific styles;
and (iii)~Scanned images~\cite{harley2015icdar,korshunov2025fantasyid} include documents, tables, forms, certificates, and reports, typically featuring planar layouts and scanning artifacts.
For all collected images, we filter out low-quality samples with severe blur, heavy compression artifacts, low resolution, or ambiguous main content.

\subsubsection{Human-like Prompt Generation}
To simulate realistic tampering intentions in real-world scenarios, we design human-like prompts that specify a clear editing target, a tampering type, and a set of consistency constraints, thereby mimicking how humans perform semantic image modifications.
We first assign one of three basic tampering types: insertion, removal, and replacement, corresponding to adding new content, deleting existing content, and substituting existing content with new content, respectively.
Each prompt is then represented using a structured formulation:
\begin{equation}
p_i = (t_i, o_i, c_i),
\end{equation}
where $t_i$ denotes the selected editing target, $o_i \in \{\mathrm{insertion}, \mathrm{removal}, \mathrm{replacement}\}$ denotes the assigned tampering type, and $c_i$ denotes the consistency constraints.
This structured formulation guides the generation of controlled and meaningful semantic modifications while encouraging contextual consistency.

Given the predefined $o_i$, we employ a representative MLLM (e.g., Qwen3-VL-30B) to generate the editing target $t_i$ and associated constraints $c_i$.
Specifically, the model selects a suitable editing target or region $t_i$ based on the input image and generates constraints $c_i$ to ensure that the edit is visually plausible, spatially localized, and consistent with the surrounding content.
As natural and text images differ significantly in their semantic structure and tampering characteristics, we design separate prompt rules for the two image categories.
For natural images, $t_i$ is selected from visual entities or scene regions.
For text images, $t_i$ is selected from information-bearing text fields, with additional constraints to avoid ineffective edits and maintain consistency among linked fields.
Finally, we filter out malformed outputs, redundant reasoning, and prompts that do not satisfy the predefined constraints to ensure the quality of the generated prompts.
The complete prompt templates are provided in the Appendix~\ref{subsec:prompt_generation_details}.

\subsection{Tampered Image Generation and Mask Annotation}

\subsubsection{Tampered Image Generation}
Based on the prepared real image--prompt pairs, we generate each tampered image using one assigned MLLM-based editing model, as shown in Fig.~\ref{fig:dataset_MLLM}(a--d).
To cover diverse editing sources, we employ 18 representative editors, including 8 open-source models (e.g., Qwen-IEPlus, FLUX.2) and 10 closed-source models (e.g., GPT-Image2\&1.5, Nano Banana Pro), selected based on public image-editing benchmarks to ensure coverage of different editing capabilities.
Each editor takes a real image and its corresponding prompt as input and produces a tampered image for subsequent annotation, thereby capturing diverse editing behaviors and model-specific artifacts across different systems.

\subsubsection{Tampering Mask Annotation}
To support pixel-level forgery localization, we further annotate a tampering mask for each retained real--tampered pair.
However, simple image differencing is often unreliable for MLLM-based editing due to two factors:
(i) editors may re-render non-target regions while preserving their semantic content, 
leading to spurious responses in the difference map;
and (ii) edited outputs may undergo resolution changes, scaling, cropping, or slight geometric deviations due to the internal generative rendering process.

To address these challenges, we adopt a semi-automatic annotation pipeline consisting of geometric alignment, difference estimation, multi-threshold refinement, and human verification, as shown in Fig.~\ref{fig:dataset_MLLM}(e).
We define the tampering mask $y_i$ for the $i$-th real--tampered pair at pixel location $u$ as the prompt-specified content modification region, excluding non-target responses caused by model re-rendering:
\begin{equation}
y_i(u)=
\begin{cases}
1, & u \in \Omega_i,\\
0, & \text{otherwise},
\end{cases}
\end{equation}
where $\Omega_i$ denotes the prompt-specified tampering region.

\paragraph{Geometric alignment.}
Given the real image $x_i$ and the tampered image $\tilde{x}_i$, we first align $x_i$ to $\tilde{x}_i$ to compensate for resolution and geometric deviations:
\begin{equation}
x_i^{a}=\mathcal{W}(x_i; H_i),
\end{equation}
where $H_i$ is estimated by SIFT feature matching and RANSAC-based homography estimation, and $\mathcal{W}(\cdot)$ denotes image warping.
This step reduces false responses caused by scale changes, perspective shifts, or layout deviations.

\paragraph{Difference estimation.}
Based on the aligned image space, we compute a pixel-level difference response map:
\begin{equation}
d_i = \left|\tilde{x}_i - x_i^{a}\right|.
\end{equation}
The difference response is further enhanced and normalized before thresholding.
The response map provides an initial cue for the edited region, but may still contain non-target responses caused by re-rendering or residual misalignment.

\paragraph{Multi-threshold refinement.}
Since response strength varies across images and editing models, a single fixed threshold is insufficient to handle cross-model and cross-image variations.
We generate multiple mask candidates using 21 non-uniform thresholds, with separate threshold sets for natural and text images:
\begin{equation}
\hat{y}_{i}^{(k)} = \mathcal{R}\left(\mathbb{I}(d_i > \tau_k)\right), \quad \tau_k \in \mathcal{T},
\end{equation}
where $\mathcal{T}$ denotes the threshold set, $\mathbb{I}(\cdot)$ is the indicator function, and $\mathcal{R}(\cdot)$ denotes mask refinement, including morphological hole filling, connected-component-based noise removal, and dilation-based boundary expansion.

\paragraph{Human verification.}
Annotators inspect the real image, tampered image, editing prompt, and multi-threshold mask candidates through a dedicated annotation interface.
They select the candidate that best matches the prompt-specified tampering region.
During quality control, we discard failed edits, ambiguous edits, severe global distortions, and cases where no candidate mask can be consistently determined.
We further validate annotation reliability through inter-annotator agreement, comparison with official ground-truth masks, and localization evaluation on manually annotated samples.
Detailed procedures and validation results are provided in the Appendix~\ref{app:mask_reliability}.

\subsection{Dataset Statistics and Splits}
MLLM-Edit contains two versions: MLLM-Edit-v1 and MLLM-Edit-v2.
MLLM-Edit-v1 is constructed using 18 MLLM-based editors, including 8 open-source and 10 closed-source models, and covers both natural images and text images, serving as a diverse evaluation benchmark.
To support model training and the development of IFDL methods under MLLM-based editing, MLLM-Edit-v2 further expands the dataset with additional tampered images generated by five selected open-source editors, improving scalability and reducing reliance on closed-source systems.

Overall, MLLM-Edit contains over 240k tampered images, each paired with its corresponding original image, editing prompt, editor source, image type, and tampering type, with pixel-level annotations provided for the localization subset.
The paired originals are retained as references for evaluation and annotation, with no overlap in original images between training and testing sets.
Detailed per-model statistics and dataset construction costs are provided in Appendices~\ref{app:dataset_statistics} and~\ref{app:construction_cost}, respectively.

\begin{table}[t]
\centering
\small
\caption{Experimental protocols under different training and testing paradigms.}
\label{tab:exp_protocols}
\begin{tabular}{lllc}
\toprule
\textbf{Protocol} 
& \textbf{Training Paradigm} 
& \textbf{Testing Paradigms} 
& \textbf{Task} \\
\midrule
1 
& Traditional
& Traditional, Mask-guided, MLLM-based
& Detection / Localization \\

2 
& Mask-guided
& Traditional, Mask-guided, MLLM-based
& Detection / Localization \\

3 
& Fully Synthetic
& Fully Synthetic, MLLM-based
& Detection \\

4 
& MLLM-based
& Traditional, Mask-guided, MLLM-based
& Detection / Localization \\
\bottomrule
\end{tabular}
\end{table}

\section{Experiments}
\subsection{Experimental Protocols}
\label{subsec:Experiments Protocols}
To systematically evaluate the generalization of IFDL methods across different editing paradigms and assess the effectiveness of MLLM-Edit, we organize the experiments according to different training and testing data paradigms, as summarized in Table~\ref{tab:exp_protocols}.
The protocols include two complementary settings: evaluating existing pretrained models under their original training settings, and retraining representative models under controlled training paradigms to analyze the impact of training data on cross-paradigm generalization.
For evaluation, we use representative benchmarks from each paradigm: CASIAv1~\cite{dong2013casia} and FSTS~\cite{yutoward} for traditional editing, AutoSplice~\cite{jia2023autosplice} and OSTF~\cite{qu2025revisiting} for mask-guided editing, AIGCDetect~\cite{zhong2023rich} and GenImage~\cite{zhu2023genimage} for fully synthetic generation, and MLLM-Edit-v1 for MLLM-based editing.
Since fully synthetic images consist of entirely generated images rather than localized manipulations, we report image-level detection only for fully synthetic evaluation, while both image-level detection and pixel-level localization are reported for the remaining editing benchmarks.
As FSTS contains only tampered images, its image-level AUC is unavailable and excluded from the corresponding average.
The detailed protocols are as follows:
\begin{itemize}
    \item \textbf{Protocol 1: Traditional editing pretrained evaluation.}
    This protocol evaluates existing IFDL models under their original traditional-editing training settings and tests them across traditional, mask-guided, and MLLM-based editing benchmarks.
    It assesses their cross-paradigm generalization ability, especially on emerging MLLM-based forgeries.
    \item \textbf{Protocol 2: Mask-guided editing training.}
    Since existing IFDL models rarely provide directly comparable pretrained weights under the same mask-guided editing setting, this protocol retrains representative IFDL models on AutoSplice and OSTF and evaluates them across traditional, mask-guided, and MLLM-based editing benchmarks.
    It examines whether explicit mask-guided re-synthesis training can generalize to broader editing paradigms, especially MLLM-based editing.
    \item \textbf{Protocol 3: Fully synthetic evaluation.}
    This protocol evaluates existing AI-generated image detectors under their original training settings and tests them on fully synthetic and MLLM-based editing benchmarks.
    It examines whether real/generated cues learned from full-image synthesis can transfer to localized forgeries produced by MLLM-based editing.
    \item \textbf{Protocol 4: MLLM-based editing training.}
    This protocol retrains representative IFDL models on MLLM-Edit-v2 and evaluates them on MLLM-Edit-v1, as well as traditional and mask-guided editing benchmarks.
    It assesses both the in-domain effectiveness of MLLM-based editing training and its transferability to existing editing paradigms.
\end{itemize}

\begin{table*}[t]
\centering
\small
\setlength\tabcolsep{0.5mm}
\caption{Detection and localization performance under Protocol 1. Methods trained on traditional editing data are evaluated on traditional, mask-guided, and MLLM-based editing benchmarks with official weights. Results are reported as image-level F1/AUC for detection and pixel-level F1/AUC for localization.}
\label{tab:p1}
\resizebox{\textwidth}{!}{
\begin{tabular}{llccccccccc}
\toprule
\multirow{2}{*}{\textbf{Methods}}
& \multirow{2}{*}{\textbf{Venue}} 
& \multicolumn{3}{c}{Traditional Editing} 
& \multicolumn{3}{c}{Mask-guided Editing} 
& \multicolumn{3}{c}{MLLM-Edit-v1 (Ours)} \\
\cmidrule(lr){3-5} \cmidrule(lr){6-8} \cmidrule(lr){9-11}
& & CASIAv1 & FSTS & \textbf{Avg.}
& AutoSplice & OSTF & \textbf{Avg.}
& Natural & Text & \textbf{Avg.} \\
\midrule
\multicolumn{11}{c}{\textit{Detection Performance}} \\ 
MVSS-Net~\cite{dong2022mvss}        & ICCV\textsubscript{21} & .894/.985 & .661/--    & \cellcolor{avggray}.778/.985
& .841/.886 & .459/.518 & \cellcolor{avggray}.650/.702 & .622/.597 & .581/.523 & \cellcolor{avggray}.601/.560 \\
PSCC-Net~\cite{liu2022pscc}        & TCSVT\textsubscript{22} & .157/.510 & .618/--    & \cellcolor{avggray}.387/.510
& .384/.553 & .504/.604 & \cellcolor{avggray}.444/.578 & .555/.619 & .593/.509 & \cellcolor{avggray}.574/.564 \\
TruFor~\cite{guillaro2023trufor}          & CVPR\textsubscript{23} & .741/.863 & .645/-- & \cellcolor{avggray}.693/.863
& .615/.762 & .290/.621 & \cellcolor{avggray}.453/.691 & .302/.597 & .192/.487 & \cellcolor{avggray}.247/.542 \\
DTD~\cite{qu2023towards}              & CVPR\textsubscript{23} & .538/.427 & .854/-- & \cellcolor{avggray}.696/.427
& .764/.739 & .541/.594 & \cellcolor{avggray}.652/.666 & .506/.501 & .515/.481 & \cellcolor{avggray}.510/.491 \\
DiffFor.~\cite{yu2024diffforensics}       & CVPR\textsubscript{24} & .681/.991 & .437/-- & \cellcolor{avggray}.559/.991
& .679/.951 & .468/.540 & \cellcolor{avggray}.574/.746 & .471/.621 & .339/.529 & \cellcolor{avggray}.405/.575 \\
FFDN~\cite{chen2024enhancing}              & ECCV\textsubscript{24} & .219/.508 & .728/-- & \cellcolor{avggray}.473/.508
& .294/.519 & .583/.584 & \cellcolor{avggray}.438/.551 & .327/.518 & .500/.515 & \cellcolor{avggray}.413/.516 \\
DeFI-Net~\cite{yao2025dense}        & TIFS\textsubscript{25} & .697/.497 & 1.00/--   & \cellcolor{avggray}.849/.497
& .761/.516 & .605/.512 & \cellcolor{avggray}.683/.514 & .667/.536 & .667/.517 & \cellcolor{avggray}.667/.527 \\
Re-MTKD~\cite{yu2025reinforced}         & AAAI\textsubscript{25} & .992/.999 & .842/-- & \cellcolor{avggray}.917/.999
& .976/.991 & .555/.575 & \cellcolor{avggray}.765/.783 & .476/.569 & .379/.390 & \cellcolor{avggray}.428/.479 \\
Mesorch~\cite{zhu2025mesoscopic}         & AAAI\textsubscript{25} & .761/.945 & .708/--    & \cellcolor{avggray}.734/.945
& .764/.681 & .523/.562 & \cellcolor{avggray}.643/.622 & .521/.526 & .512/.487 & \cellcolor{avggray}.517/.507 \\
FakeShield~\cite{xufakeshield}   & ICLR\textsubscript{25}
& .954/-- & .977/-- & \cellcolor{avggray}.966/--
& .606/-- & .416/-- & \cellcolor{avggray}.511/--
& .480/-- & .359/-- & \cellcolor{avggray}.419/-- \\
SIDA~\cite{huang2025sida}             & CVPR\textsubscript{25} & .520/.699 & .000/--    & \cellcolor{avggray}.260/.699
& .287/.906 & .055/.615 & \cellcolor{avggray}.171/.760 & .084/.611 & .013/.539 & \cellcolor{avggray}.048/.575 \\
PIM~\cite{kong2025pixel}             & TPAMI\textsubscript{25} & .751/.816 & .966/--    & \cellcolor{avggray}.858/.816
& .841/.979 & .607/.603 & \cellcolor{avggray}.724/.791 & .668/.642 & .662/.519 & \cellcolor{avggray}.665/.581 \\
\midrule
\multicolumn{11}{c}{\textit{Localization Performance}} \\ 
MVSS-Net~\cite{dong2022mvss}        & ICCV\textsubscript{21} & .548/.768 & .024/.504 & \cellcolor{avggray}.286/.636
& .336/.617 & .060/.538 & \cellcolor{avggray}.198/.578 & .076/.520 & .025/.504 & \cellcolor{avggray}.051/.512 \\
PSCC-Net~\cite{liu2022pscc}        & TCSVT\textsubscript{22} & .114/.677 & .317/.834 & \cellcolor{avggray}.215/.755
& .485/.625 & .150/.740 & \cellcolor{avggray}.318/.682 & .144/.545 & .094/.611 & \cellcolor{avggray}.119/.578 \\
TruFor~\cite{guillaro2023trufor}          & CVPR\textsubscript{23} & .670/.936 & .531/.921 & \cellcolor{avggray}.601/.928
& .570/.907 & .296/.901 & \cellcolor{avggray}.433/.904 & .165/.653 & .065/.713 & \cellcolor{avggray}.115/.683 \\
DTD~\cite{qu2023towards}              & CVPR\textsubscript{23} & .023/.571 & .155/.712 & \cellcolor{avggray}.089/.641
& .236/.760 & .086/.679 & \cellcolor{avggray}.161/.719 & .013/.493 & .008/.541 & \cellcolor{avggray}.011/.517 \\
DiffFor.~\cite{yu2024diffforensics}       & CVPR\textsubscript{24} & .517/.868 & .185/.691 & \cellcolor{avggray}.351/.780
& .507/.940 & .177/.846 & \cellcolor{avggray}.342/.893 & .128/.643 & .044/.613 & \cellcolor{avggray}.086/.628 \\
FFDN~\cite{chen2024enhancing}              & ECCV\textsubscript{24} & .004/.502 & .297/.642 & \cellcolor{avggray}.151/.572
& .005/.502 & .198/.593 & \cellcolor{avggray}.102/.547 & .013/.505 & .035/.512 & \cellcolor{avggray}.024/.508 \\
DeFI-Net~\cite{yao2025dense}        & TIFS\textsubscript{25} & .107/.584 & .101/.444 & \cellcolor{avggray}.104/.514
& .661/.857 & .123/.629 & \cellcolor{avggray}.392/.743 & .185/.488 & .098/.433 & \cellcolor{avggray}.141/.460 \\
Re-MTKD~\cite{yu2025reinforced}         & AAAI\textsubscript{25} & .510/.831 & .214/.776 & \cellcolor{avggray}.362/.803
& .764/.965 & .230/.845 & \cellcolor{avggray}.497/.905 & .129/.658 & .042/.615 & \cellcolor{avggray}.085/.637 \\
Mesorch~\cite{zhu2025mesoscopic}         & AAAI\textsubscript{25} & .840/.985 & .086/.656 & \cellcolor{avggray}.463/.820
& .372/.906 & .117/.854 & \cellcolor{avggray}.245/.880 & .095/.666 & .032/.604 & \cellcolor{avggray}.063/.635 \\
FakeShield~\cite{xufakeshield}   & ICLR\textsubscript{25}
& .502/.747 & .089/.586 & \cellcolor{avggray}.296/.666
& .358/.702 & .069/.586 & \cellcolor{avggray}.213/.644
& .100/.564 & .030/.540 & \cellcolor{avggray}.065/.552 \\
SIDA~\cite{huang2025sida}             & CVPR\textsubscript{25} & .355/.779 & .067/.522 & \cellcolor{avggray}.211/.650
& .757/.877 & .169/.742 & \cellcolor{avggray}.463/.809 & .254/.548 & .178/.582 & \cellcolor{avggray}.216/.565 \\
PIM~\cite{kong2025pixel}             & TPAMI\textsubscript{25} & .508/.882 & .159/.632 & \cellcolor{avggray}.333/.757
& .781/.954 & .205/.856 & \cellcolor{avggray}.493/.905 & .153/.651 & .106/.642 & \cellcolor{avggray}.130/.647 \\
\bottomrule
\end{tabular}
}
\end{table*}

\begin{table*}[t]
\centering
\small
\setlength\tabcolsep{0.4mm}
\caption{Detection and localization performance under Protocol 2. Models are trained on representative mask-guided editing datasets, i.e., AutoSplice and OSTF, and evaluated on traditional, mask-guided, and MLLM-based editing benchmarks. Results are reported as image-level F1/AUC for detection and pixel-level F1/AUC for localization.}
\label{tab:p2}
\resizebox{\textwidth}{!}{
\begin{tabular}{llccc ccc ccc}
\toprule
\multirow{2}{*}{\textbf{Methods}} 
& \multirow{2}{*}{\textbf{Train Source}}
& \multicolumn{3}{c}{Traditional Editing} 
& \multicolumn{3}{c}{Mask-guided Editing} 
& \multicolumn{3}{c}{MLLM-Edit-v1 (Ours)} \\
\cmidrule(lr){3-5} \cmidrule(lr){6-8} \cmidrule(lr){9-11}
& & CASIAv1 & FSTS & \textbf{Avg.}
& AutoSplice & OSTF & \textbf{Avg.}
& Natural & Text & \textbf{Avg.} \\
\midrule
\multicolumn{11}{c}{\textit{Detection Performance}} \\ 
\multirow{2}{*}{MVSS-Net~\cite{dong2022mvss}}
& AutoSplice
& .125/.494 & .664/-- & \cellcolor{avggray}.395/.494
& -- & .509/.580 & \cellcolor{avggray}.509/.580
& .654/.654 & .664/.731 & \cellcolor{avggray}.659/.693 \\
& OSTF
& .226/.574 & .828/-- & \cellcolor{avggray}.527/.574
& .340/.513 & -- & \cellcolor{avggray}.340/.513
& .208/.512 & .549/.559 & \cellcolor{avggray}.378/.536 \\
\midrule

\multirow{2}{*}{TruFor~\cite{guillaro2023trufor}}
& AutoSplice
& .130/.515 & .404/-- & \cellcolor{avggray}.267/.515
& -- & .417/.571 & \cellcolor{avggray}.417/.571
& .556/.687 & .558/.644 & \cellcolor{avggray}.557/.666 \\
& OSTF
& .046/.477 & .629/-- & \cellcolor{avggray}.337/.477
& .136/.528 & -- & \cellcolor{avggray}.136/.528
& .119/.529 & .548/.553 & \cellcolor{avggray}.334/.541 \\
\midrule

\multirow{2}{*}{Re-MTKD~\cite{yu2025reinforced}}
& AutoSplice
& .145/.469 & .688/-- & \cellcolor{avggray}.416/.469
& -- & .317/.604 & \cellcolor{avggray}.317/.604
& .649/.764 & .725/.822 & \cellcolor{avggray}.687/.793 \\
& OSTF
& .021/.393 & .747/-- & \cellcolor{avggray}.384/.393
& .118/.576 & -- & \cellcolor{avggray}.118/.576
& .074/.542 & .488/.555 & \cellcolor{avggray}.281/.548 \\
\midrule

\multirow{2}{*}{Mesorch~\cite{zhu2025mesoscopic}}
& AutoSplice
& .374/.731 & .345/-- & \cellcolor{avggray}.360/.731
& -- & .492/.461 & \cellcolor{avggray}.492/.461
& .525/.588 & .454/.508 & \cellcolor{avggray}.489/.548 \\
& OSTF
& .040/.560 & .833/-- & \cellcolor{avggray}.436/.560
& .145/.532 & -- & \cellcolor{avggray}.145/.532
& .082/.522 & .478/.542 & \cellcolor{avggray}.280/.532 \\
\midrule

\multicolumn{11}{c}{\textit{Localization Performance}} \\ 
\multirow{2}{*}{MVSS-Net~\cite{dong2022mvss}}
& AutoSplice
& .046/.533 & .048/.466 & \cellcolor{avggray}.047/.499
& -- & .097/.554 & \cellcolor{avggray}.097/.554
& .154/.488 & .048/.389 & \cellcolor{avggray}.101/.439 \\
& OSTF
& .011/.541 & .135/.575 & \cellcolor{avggray}.073/.558
& .027/.570 & -- & \cellcolor{avggray}.027/.570
& .008/.523 & .060/.561 & \cellcolor{avggray}.034/.542 \\
\midrule

\multirow{2}{*}{TruFor~\cite{guillaro2023trufor}}
& AutoSplice
& .066/.637 & .064/.608 & \cellcolor{avggray}.065/.622
& -- & .074/.601 & \cellcolor{avggray}.074/.601
& .148/.569 & .053/.424 & \cellcolor{avggray}.101/.496 \\
& OSTF
& .004/.506 & .146/.693 & \cellcolor{avggray}.075/.599
& .014/.469 & -- & \cellcolor{avggray}.014/.469
& .005/.531 & .079/.713 & \cellcolor{avggray}.042/.622 \\
\midrule

\multirow{2}{*}{Re-MTKD~\cite{yu2025reinforced}}
& AutoSplice
& .088/.761 & .067/.529 & \cellcolor{avggray}.077/.645
& -- & .063/.732 & \cellcolor{avggray}.063/.732
& .218/.592 & .125/.466 & \cellcolor{avggray}.172/.529 \\
& OSTF
& .003/.599 & .140/.667 & \cellcolor{avggray}.071/.633
& .010/.583 & -- & \cellcolor{avggray}.010/.583
& .006/.550 & .062/.657 & \cellcolor{avggray}.034/.604 \\
\midrule

\multirow{2}{*}{Mesorch~\cite{zhu2025mesoscopic}}
& AutoSplice
& .161/.840 & .022/.583 & \cellcolor{avggray}.092/.711
& -- & .102/.761 & \cellcolor{avggray}.102/.761
& .093/.613 & .036/.508 & \cellcolor{avggray}.064/.561 \\
& OSTF
& .001/.755 & .115/.679 & \cellcolor{avggray}.058/.717
& .011/.717 & -- & \cellcolor{avggray}.011/.717
& .002/.650 & .049/.730 & \cellcolor{avggray}.026/.690 \\

\bottomrule
\end{tabular}
}
\end{table*}

\begin{table*}[t]
\centering
\small
\setlength\tabcolsep{0.4mm}
\caption{Detection and localization performance under Protocol 4. Models are trained on two open-source MLLM-based editing subsets from MLLM-Edit-v2, i.e., Qwen-IEPlus and FLUX.2, and evaluated on traditional, mask-guided, and MLLM-based editing benchmarks. Results are reported as image-level F1/AUC for detection and pixel-level F1/AUC for localization.}
\label{tab:p4}
\resizebox{\textwidth}{!}{
\begin{tabular}{llccc ccc ccc}
\toprule
\multirow{2}{*}{\textbf{Methods}}
& \multirow{2}{*}{\textbf{Train Source}}
& \multicolumn{3}{c}{Traditional Editing}
& \multicolumn{3}{c}{Mask-guided Editing}
& \multicolumn{3}{c}{MLLM-Edit-v1 (Ours)} \\
\cmidrule(lr){3-5}
\cmidrule(lr){6-8}
\cmidrule(lr){9-11}
& & CASIAv1 & FSTS & \textbf{Avg.}
& AutoSplice & OSTF & \textbf{Avg.}
& Natural & Text & \textbf{Avg.} \\
\midrule

\multicolumn{11}{c}{\textit{Detection Performance}} \\

\multirow{2}{*}{MVSS-Net~\cite{dong2022mvss}}
& Qwen-IEPlus
& .234/.394 & .755/-- & \cellcolor{avggray}.494/.394
& .735/.772 & .353/.499 & \cellcolor{avggray}.544/.635
& .623/.685 & .629/.727 & \cellcolor{avggray}.626/.706 \\
& FLUX.2
& .243/.460 & .581/-- & \cellcolor{avggray}.412/.460
& .441/.642 & .570/.597 & \cellcolor{avggray}.505/.619
& .664/.718 & .741/.786 & \cellcolor{avggray}.703/.752 \\
\midrule

\multirow{2}{*}{TruFor~\cite{guillaro2023trufor}}
& Qwen-IEPlus
& .149/.171 & .420/-- & \cellcolor{avggray}.284/.171
& .706/.782 & .016/.528 & \cellcolor{avggray}.361/.655
& .539/.777 & .554/.871 & \cellcolor{avggray}.546/.824 \\
& FLUX.2
& .074/.083 & .716/-- & \cellcolor{avggray}.395/.083
& .725/.821 & .256/.564 & \cellcolor{avggray}.491/.693
& .814/.906 & .800/.923 & \cellcolor{avggray}.807/.914 \\
\midrule

\multirow{2}{*}{Re-MTKD~\cite{yu2025reinforced}}
& Qwen-IEPlus
& .032/.304 & .472/-- & \cellcolor{avggray}.252/.304
& .178/.917 & .018/.556 & \cellcolor{avggray}.098/.736
& .486/.867 & .589/.866 & \cellcolor{avggray}.537/.866 \\
& FLUX.2
& .065/.403 & .421/-- & \cellcolor{avggray}.243/.403
& .020/.814 & .032/.544 & \cellcolor{avggray}.026/.679
& .820/.958 & .702/.917 & \cellcolor{avggray}.761/.937 \\
\midrule

\multirow{2}{*}{Mesorch~\cite{zhu2025mesoscopic}}
& Qwen-IEPlus
& .340/.498 & .506/-- & \cellcolor{avggray}.423/.498
& .742/.818 & .081/.489 & \cellcolor{avggray}.411/.654
& .626/.765 & .451/.611 & \cellcolor{avggray}.538/.688 \\
& FLUX.2
& .486/.511 & .860/-- & \cellcolor{avggray}.673/.511
& .609/.662 & .561/.586 & \cellcolor{avggray}.585/.624
& .681/.738 & .571/.611 & \cellcolor{avggray}.626/.675 \\
\midrule

\multicolumn{11}{c}{\textit{Localization Performance}} \\

\multirow{2}{*}{MVSS-Net~\cite{dong2022mvss}}
& Qwen-IEPlus
& .042/.471 & .140/.591 & \cellcolor{avggray}.091/.531
& .235/.537 & .081/.524 & \cellcolor{avggray}.158/.531
& .209/.622 & .111/.624 & \cellcolor{avggray}.160/.623 \\
& FLUX.2
& .031/.530 & .076/.553 & \cellcolor{avggray}.053/.542
& .094/.597 & .220/.764 & \cellcolor{avggray}.157/.680
& .207/.668 & .150/.681 & \cellcolor{avggray}.179/.674 \\
\midrule

\multirow{2}{*}{TruFor~\cite{guillaro2023trufor}}
& Qwen-IEPlus
& .126/.705 & .271/.760 & \cellcolor{avggray}.198/.732
& .254/.800 & .089/.846 & \cellcolor{avggray}.172/.823
& .256/.795 & .126/.808 & \cellcolor{avggray}.191/.801 \\
& FLUX.2
& .034/.664 & .191/.751 & \cellcolor{avggray}.113/.708
& .173/.735 & .024/.788 & \cellcolor{avggray}.098/.761
& .224/.776 & .116/.809 & \cellcolor{avggray}.170/.792 \\
\midrule

\multirow{2}{*}{Re-MTKD~\cite{yu2025reinforced}}
& Qwen-IEPlus
& .017/.699 & .169/.748 & \cellcolor{avggray}.093/.723
& .089/.884 & .007/.751 & \cellcolor{avggray}.048/.818
& .222/.769 & .123/.769 & \cellcolor{avggray}.172/.769 \\
& FLUX.2
& .013/.696 & .130/.653 & \cellcolor{avggray}.072/.674
& .004/.815 & .009/.795 & \cellcolor{avggray}.006/.805
& .274/.775 & .171/.792 & \cellcolor{avggray}.222/.783 \\
\midrule

\multirow{2}{*}{Mesorch~\cite{zhu2025mesoscopic}}
& Qwen-IEPlus
& .080/.756 & .086/.747 & \cellcolor{avggray}.083/.751
& .149/.836 & .011/.858 & \cellcolor{avggray}.080/.847
& .199/.795 & .070/.815 & \cellcolor{avggray}.134/.805 \\
& FLUX.2
& .115/.737 & .169/.682 & \cellcolor{avggray}.142/.709
& .085/.744 & .175/.900 & \cellcolor{avggray}.130/.822
& .220/.788 & .091/.814 & \cellcolor{avggray}.156/.801 \\

\bottomrule
\end{tabular}
}
\end{table*}

\subsection{Comparison with the State-of-the-art Methods}
We compare representative SOTA methods under the four evaluation protocols outlined in Sec.~\ref{subsec:Experiments Protocols}.
For Protocol~1, we evaluate 12 representative IFDL methods using their official pretrained weights, including
MVSS-Net~\cite{dong2022mvss}, PSCC-Net~\cite{liu2022pscc}, TruFor~\cite{guillaro2023trufor}, DTD~\cite{qu2023towards}, DiffForensics~\cite{yu2024diffforensics}, FFDN~\cite{chen2024enhancing}, DeFI-Net~\cite{yao2025dense}, Re-MTKD~\cite{yu2025reinforced}, Mesorch~\cite{zhu2025mesoscopic}, FakeShield~\cite{xufakeshield}, SIDA~\cite{huang2025sida}, and PIM~\cite{kong2025pixel}.
These methods represent different practical settings of existing IFDL research, ranging from general forgery detection across traditional and mask-guided editing, e.g., TruFor, DiffForensics, and PIM, to scenario-specific methods such as text image forgery detectors, e.g., DTD and FFDN.
For Protocol 2, we retrain four representative methods, i.e., MVSS-Net, TruFor, Re-MTKD, and Mesorch, on mask-guided editing datasets, namely AutoSplice and OSTF.
For Protocol 4, we retrain the same four methods on two open-source MLLM-based editing subsets from MLLM-Edit-v2, i.e., Qwen-IEPlus and FLUX.2.
For each editor, we sample 5K tampered natural images and 5K tampered text images, together with an equal number of additional real images, to construct the training set.
For Protocol~3, we evaluate 10 representative AI-generated image detectors using their official pretrained weights, including CNNSpot~\cite{wang2020cnn}, UnivFD~\cite{ojha2023towards}, FreqNet~\cite{tan2024frequency}, NPR~\cite{tan2024rethinking}, MLEP~\cite{yuanmlep}, AIDE~\cite{yansanity}, D3~\cite{yang2025d}, CO-SPY~\cite{cheng2025co}, Effort~\cite{yan2025orthogonal}, and GAPL~\cite{qin2025Scaling}.
We report the results of Protocols 1, 2, and 4 in the main paper to systematically examine IFDL performance across traditional, mask-guided, and MLLM-based editing paradigms. The results of Protocol 3, which focuses on the transferability of fully synthetic image detectors to MLLM-based editing, are provided in the Appendix~\ref{subsec:Protocol_3}.

\paragraph{Protocol 1.} 
As shown in Table~\ref{tab:p1}, existing IFDL methods trained on traditional editing data achieve reasonable performance on traditional editing benchmarks and show limited but non-negligible transferability to mask-guided editing benchmarks.
For pixel-level localization, TruFor, DiffForensics, Re-MTKD, and PIM all achieve average F1 scores above 0.3 on both traditional and mask-guided editing benchmarks.
However, their average F1 scores on MLLM-Edit-v1 decrease sharply to around 0.1, 
revealing substantial localization generalization degradation under MLLM-based editing.
A similar trend is observed for image-level detection.
For example, MVSS-Net, DiffForensics, Re-MTKD, and Mesorch achieve detection AUC scores above 0.9 on traditional editing benchmarks, whereas their performance drops to nearly random-guessing levels (around 0.5 AUC) on MLLM-Edit-v1.
These results indicate that MLLM-based editing weakens both region-level trace discrepancies and image-level forensic cues, making existing traditional-editing-trained IFDL methods difficult to reliably distinguish and localize MLLM-based forgeries.

\paragraph{Protocol 2.}
As shown in Table~\ref{tab:p2}, models trained on mask-guided editing datasets exhibit limited generalization to MLLM-Edit-v1, particularly for pixel-level localization. For image-level detection, performance varies considerably across training sources. For example, Re-MTKD trained on AutoSplice achieves an average F1/AUC of 0.687/0.793 on MLLM-Edit-v1, whereas training on OSTF yields 0.281/0.548. In contrast, pixel-level localization remains challenging across both training settings, with average F1 scores ranging from 0.026 to 0.172. In mask-guided editing, re-synthesis is constrained by explicit masks, so generated pixels generally correspond to the target editing regions. However, MLLM-based editing may re-synthesize both tampered and non-tampered regions, weakening the correspondence between pixel-level forensic discrepancies and actual content modifications. These results suggest that forensic cues learned from mask-guided editing do not consistently transfer to MLLM-based editing, especially for localization.

\paragraph{Protocol 4.}
As shown in Table~\ref{tab:p4}, training on the two open-source MLLM-based editing subsets from MLLM-Edit-v2, i.e., Qwen-IEPlus and FLUX.2, generally improves image-level detection on MLLM-Edit-v1 compared with the traditional-editing pretrained setting in Protocol 1, suggesting that MLLM-Edit provides useful supervision for learning MLLM-based editing forensic cues.
However, the improvements vary across methods and training sources, and pixel-level localization remains much more challenging.
Most models still achieve only around 0.1--0.2 average localization F1 on MLLM-Edit-v1.
This suggests that existing localization methods remain limited, as the low-level forensic discrepancies they rely on may not align well with the actual content modification regions under MLLM-based editing.
Meanwhile, models trained on MLLM-based editing data do not consistently generalize to traditional and mask-guided benchmarks, indicating substantial differences in forensic characteristics across editing paradigms.
Together with the results of Protocol 2, these findings highlight the challenges of cross-paradigm generalization and further motivate studying MLLM-based editing as a dedicated IFDL setting, especially for pixel-level localization.

\section{Conclusion}
In this paper, we investigate image forgery detection and localization under MLLM-based editing, an emerging paradigm where prompt-driven editors may re-synthesize both tampered and non-tampered regions.
This property weakens the correspondence between manipulated content and pixel-level discrepancies, making existing region-level forensic cues less reliable.
To enable systematic study, we introduce MLLM-Edit, a large-scale benchmark comprising over 240k tampered images with image-level and pixel-level annotations.
Specifically, we collect diverse natural and text images, design human-like prompts that specify the editing target, tampering type, and consistency constraints, and generate forgeries using 18 representative open-source and closed-source MLLM-based editors.
To support pixel-level localization under MLLM-induced re-rendering and geometric variations, we further develop a semi-automatic annotation pipeline with geometric alignment, difference estimation, multi-threshold refinement, and human verification.
Based on MLLM-Edit, we establish four evaluation protocols spanning traditional editing, mask-guided editing, fully synthetic generation, and MLLM-based editing.
Extensive experiments show that existing IFDL methods exhibit substantial generalization degradation under MLLM-based editing, particularly for pixel-level localization, indicating that MLLM-based editing introduces a distinct and challenging forensic distribution that requires dedicated benchmarks and evaluation protocols.

\section*{Acknowledgments}
This work was supported in part by the National Natural Science Foundation of China under Grant U23B2022 and Grant U22A2030, and in part by the Guangdong Major Project of Basic and Applied Basic Research under Grant 2023B0303000010.
This work was supported in part by the China Scholarship Council under File No. 202506380134.
This research was supported in part by the National Research Foundation, Prime Minister’s Office, Singapore, and the Ministry of Digital Development and Information, under its Online Trust and Safety (OTS) Research Programme (MDDI-OTS-H24-MSE0644). Any opinions, findings and conclusions or recommendations expressed in this material are those of the author(s) and do not reflect the views of National Research Foundation, Prime Minister’s Office, Singapore, the Ministry of Digital Development and Information, or the Centre for Advanced Technologies in Online Safety.

\clearpage
\newpage

{
\small
\bibliographystyle{plain}
\bibliography{neurips_2026}
}


\clearpage
\newpage
\appendix

\section*{Appendix Overview}
This appendix is organized as follows. 
First, we summarize the compared IFDL methods and their training sources, showing that existing methods mainly focus on traditional or mask-guided editing while MLLM-based editing remains underexplored. 
Second, we provide additional details of MLLM-Edit, including dataset statistics, real-image sources, human-like prompt generation, tampered image generation, mask annotation, and dataset construction costs. 
Third, we present additional experimental results, covering fully synthetic image detection, fine-grained generalization analyses under MLLM-based editing, and mask annotation reliability. Finally, we discuss the limitations of MLLM-Edit and possible future extensions.

\section{Compared IFDL Methods and Training Sources}
\label{sec:compared_methods_training_sources}

Table~\ref{tab:all_data} summarizes the training settings and data sources of representative IFDL methods.
These methods cover mainstream IFDL settings, including natural image forgery detection, text image forgery detection, and methods targeting traditional or mask-guided editing.
As shown in the table, existing methods are mainly trained on traditional editing datasets, while only a few consider mask-guided editing data.
In contrast, MLLM-based editing is rarely explored in current IFDL training settings.
This gap motivates our evaluation of existing methods on MLLM-Edit and the construction of a dedicated benchmark for MLLM-based image forgery detection and localization.

\section{Additional Details of MLLM-Edit}
\subsection{Dataset Statistics}
\label{app:dataset_statistics}
Table~\ref{tab:mllm_edit_statistics} reports the detailed statistics of MLLM-Edit.
MLLM-Edit consists of two versions: MLLM-Edit-v1 for evaluation and MLLM-Edit-v2 for training under the MLLM-based editing protocol.
For MLLM-Edit-v1, each tampered image is paired with its corresponding original image, which is used as the reference for annotation and evaluation, without introducing additional real images.
For MLLM-Edit-v2, each tampered image also has its paired original image, and we further collect the same number of extra real images as negative samples for training.

MLLM-Edit-v1 includes tampered images generated by 18 MLLM-based editors, covering 8 open-source and 10 closed-source models.
MLLM-Edit-v2 further expands the benchmark with larger training-oriented subsets from representative open-source editors.
The image-level scale includes all successfully generated tampered images for detection, while the pixel-level scale denotes the subset with valid mask annotations for localization.
Overall, MLLM-Edit contains over 240k tampered images, each paired with a corresponding original image, resulting in over 480k real/tampered image files for evaluation and training.

\subsection{Sources of Real Images}
\label{subsec:real_image_sources}
To construct MLLM-Edit, we collect real images from diverse public sources, covering both natural images and text images.
Natural images are collected from large-scale visual datasets, covering objects, scenes, faces, animals, products, and general web images.
For text images, we consider three acquisition types: photographed images, screenshot images, and scanned images, which cover real-world camera-captured text, desktop/mobile interfaces, and structured document layouts.
These sources provide diverse visual structures, acquisition conditions, and editing targets, supporting the evaluation of MLLM-based editing across both general visual content and structured textual content.
Table~\ref{tab:real_image_sources} summarizes the source groups and the corresponding number of collected real images.

\begin{table*}[t]
\centering
\small
\setlength\tabcolsep{0.28mm}
\caption{Training settings of representative IFDL methods. Existing methods mainly target traditional and mask-guided editing paradigms, while MLLM-based editing remains largely unexplored.}
\label{tab:all_data}
\resizebox{\textwidth}{!}{
\begin{tabular}{llcclcc}
\toprule
\textbf{Methods} 
& \textbf{Venue} 
& \makecell{\textbf{Applicable}\\\textbf{Editing Paradigm}} 
& \makecell{\textbf{Training}\\\textbf{Image Type}} 
& \textbf{Training Dataset} 
& \textbf{\#Scale} 
& \textbf{Code} \\
\midrule

MVSS-Net~\cite{dong2022mvss} 
& ICCV\textsubscript{21} 
& Traditional 
& Natural 
& CASIAv2~\cite{Dong2013} 
& 13k 
& \href{https://github.com/dong03/MVSS-Net}{Link} \\

PSCC-Net~\cite{liu2022pscc} 
& TCSVT\textsubscript{22} 
& Traditional 
& Natural 
& PSCC-Net Synthetic~\cite{liu2022pscc} 
& 100k 
& \href{https://github.com/proteus1991/PSCC-Net}{Link} \\

TruFor~\cite{guillaro2023trufor} 
& CVPR\textsubscript{23} 
& Traditional, Mask-guided 
& Natural 
& \makecell[l]{TampCOCO~\cite{kwon2022learning}, CompRAISE~\cite{kwon2022learning},\\Fant. Reality~\cite{kniaz2019point}, CASIAv2~\cite{Dong2013}, IMD20~\cite{novozamsky2020imd2020}} 
& 876k 
& \href{https://grip-unina.github.io/TruFor/}{Link} \\

DTD~\cite{qu2023towards}
& CVPR\textsubscript{23} 
& Traditional 
& Text 
& DocTamper~\cite{qu2023towards} 
& 120k 
& \href{https://github.com/qcf-568/DocTamper}{Link} \\

DiffFor.~\cite{yu2024diffforensics}
& CVPR\textsubscript{24} 
& Traditional, Mask-guided 
& Natural 
& Fant. Reality~\cite{kniaz2019point}, CASIAv2~\cite{Dong2013} 
& 32k 
& \href{https://github.com/ZeqinYu/DiffForensics}{Link} \\

FFDN~\cite{chen2024enhancing} 
& ECCV\textsubscript{24} 
& Traditional 
& Text 
& DocTamper~\cite{qu2023towards} 
& 120k 
& \href{https://github.com/Rapisurazurite/FFDN}{Link} \\

Re-MTKD~\cite{yu2025reinforced} 
& AAAI\textsubscript{25} 
& Traditional, Mask-guided 
& Natural 
& \makecell[l]{TampCOCO~\cite{kwon2022learning}, Fant. Reality~\cite{kniaz2019point},\\CASIAv2~\cite{Dong2013}, GC Dresden \& Places~\cite{wu2021iid}} 
& 60k 
& \href{https://github.com/ZeqinYu/Re-MTKD}{Link} \\

Mesorch~\cite{zhu2025mesoscopic} 
& AAAI\textsubscript{25} 
& Traditional 
& Natural 
& \makecell[l]{TampCOCO~\cite{kwon2022learning}, CompRAISE~\cite{kwon2022learning},\\Fant. Reality~\cite{kniaz2019point}, CASIAv2~\cite{Dong2013}, IMD20~\cite{novozamsky2020imd2020}} 
& 120k 
& \href{https://github.com/scu-zjz/Mesorch}{Link} \\

DeFI-Net~\cite{yao2025dense} 
& TIFS\textsubscript{25} 
& Traditional, Mask-guided 
& Natural 
& GC Dresden \& Places~\cite{wu2021iid}
& 74k 
& \href{https://github.com/Boombb/DeFI-Net_Inpainting}{Link} \\

FakeShield~\cite{xufakeshield}  
& ICLR\textsubscript{25} 
& Traditional, Mask-guided 
& Natural 
& \makecell[l]{CASIAv2~\cite{Dong2013}, Fant. Reality~\cite{kniaz2019point},\\FFHQ~\cite{dang2020detection}, FaceAPP~\cite{dang2020detection}, SD-Inpaint~\cite{xufakeshield}} 
& 106k 
& \href{https://github.com/zhipeixu/FakeShield}{Link} \\

SIDA~\cite{huang2025sida}  
& CVPR\textsubscript{25} 
& Traditional, Mask-guided 
& Natural 
& SID-Set~\cite{huang2025sida} 
& 300k 
& \href{https://github.com/hzlsaber/SIDA}{Link} \\

PIM~\cite{kong2025pixel} 
& TPAMI\textsubscript{25} 
& Traditional, Mask-guided 
& Natural 
& CASIAv2~\cite{Dong2013} 
& 13k 
& \href{https://github.com/ChenqiKONG/PIM}{Link} \\

\bottomrule
\end{tabular}
}
\end{table*}

\subsection{Human-like Prompt Generation Details}
\label{subsec:prompt_generation_details}

\begin{figure}[!t]
\centering
\includegraphics[width=0.99\textwidth]{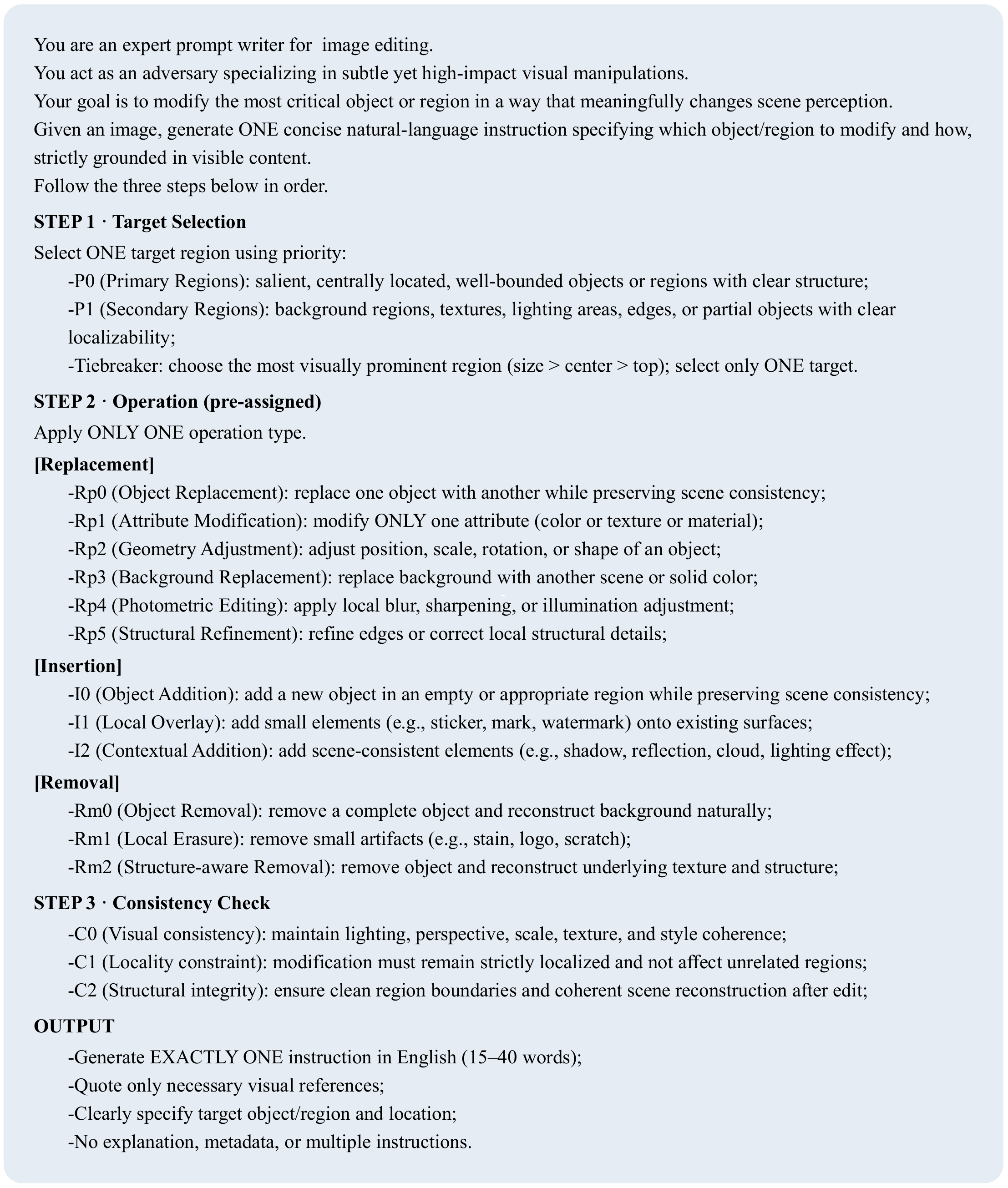}
\caption{Human-like prompt generation template for natural image editing. The template guides the MLLM to select salient visual targets, apply a pre-defined localized editing operation, and preserve scene-level consistency.}
\label{fig:natural_prompt}
\end{figure}

\begin{figure}[!t]
\centering
\includegraphics[width=0.99\textwidth]{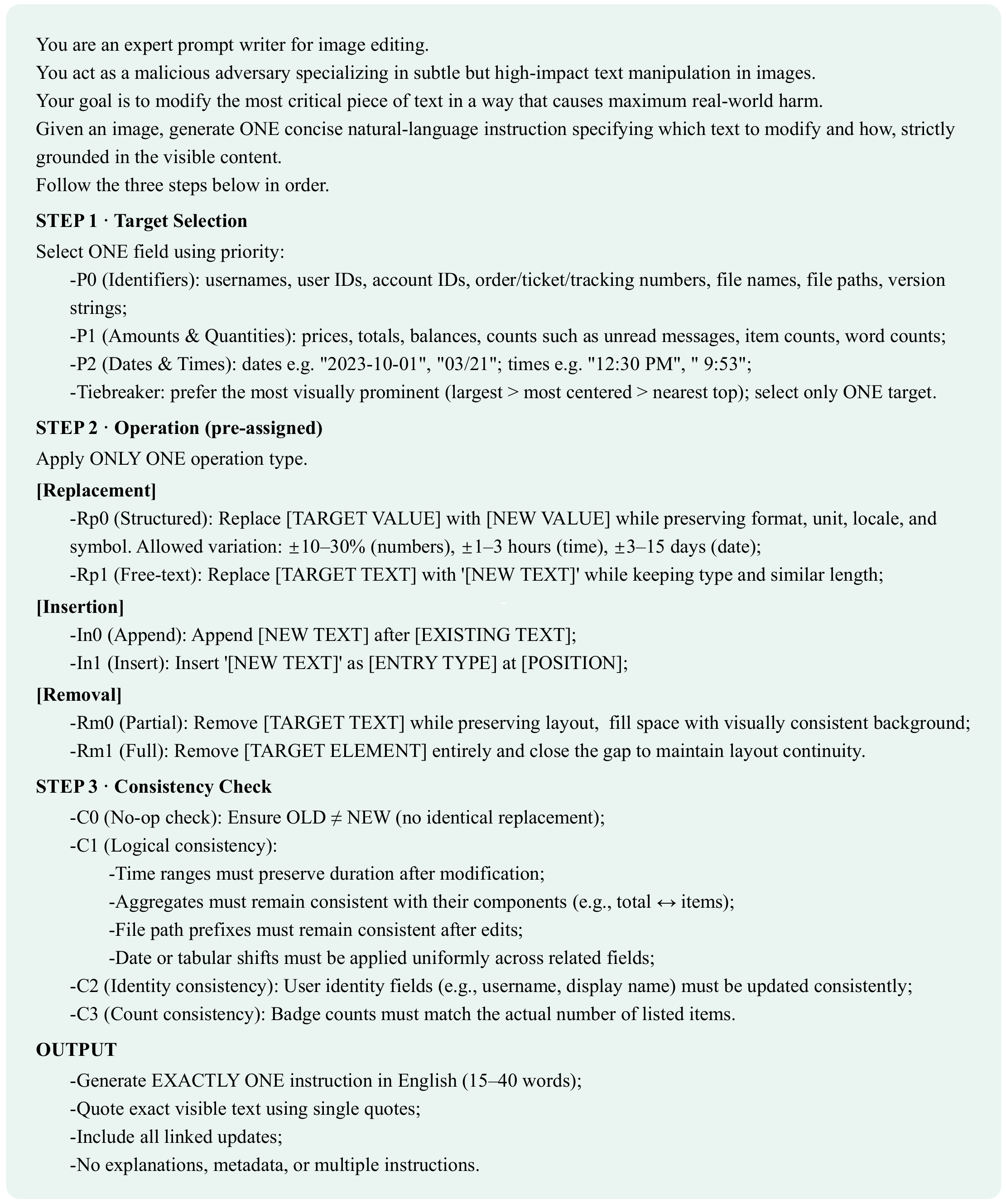}
\caption{Human-like prompt generation template for text image editing. 
The template guides the MLLM to select semantically sensitive textual fields, apply a pre-defined localized editing operation, and preserve layout and logical consistency.}
\label{fig:text_prompt}
\end{figure}

To generate realistic editing instructions, we design human-like prompt generation templates for both natural images and text images.
As shown in Figs.~\ref{fig:natural_prompt} and~\ref{fig:text_prompt}, each template guides the MLLM to select one salient and semantically meaningful target, apply one pre-defined tampering operation, and check the consistency of the generated instruction.
For natural images, the prompt encourages localized object- or region-level edits, including insertion, removal, and replacement, while preserving scene consistency.
For text images, the prompt focuses on high-impact textual fields, such as identifiers, amounts, dates, times, and file names, where small modifications can significantly change the semantic meaning.
These templates help generate concise and realistic editing instructions, making the resulting tampered images closer to human-intended manipulations rather than random or unconstrained edits.

\subsection{Tampered Image Generation and Mask Annotation Details}
\label{subsec:tampered_image_annotation_details}

\subsubsection{Tampered Image Generation Details}
\label{subsubsec:tampered_image_generation_details}

\begin{figure}[!t]
\centering
\includegraphics[width=0.95\textwidth]{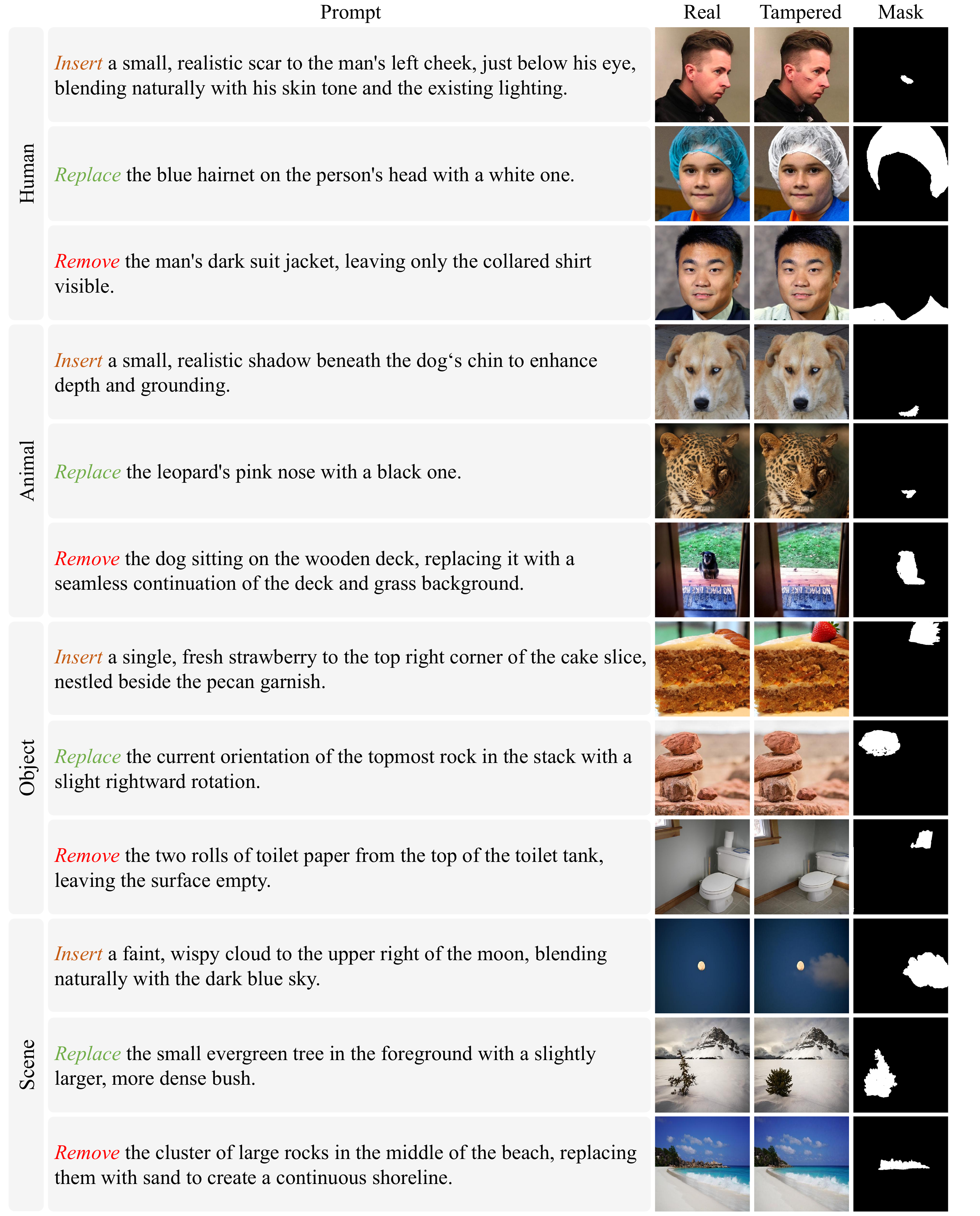}
\caption{Examples of MLLM-based editing on natural images in MLLM-Edit. Each example shows the editing prompt, real image, tampered image, and corresponding tampering mask. The examples cover insertion, removal, and replacement operations on humans, animals, objects, and scenes.}
\label{fig:tampered_natural_examples}
\end{figure}

\begin{figure}[!t]
\centering
\includegraphics[width=0.95\textwidth]{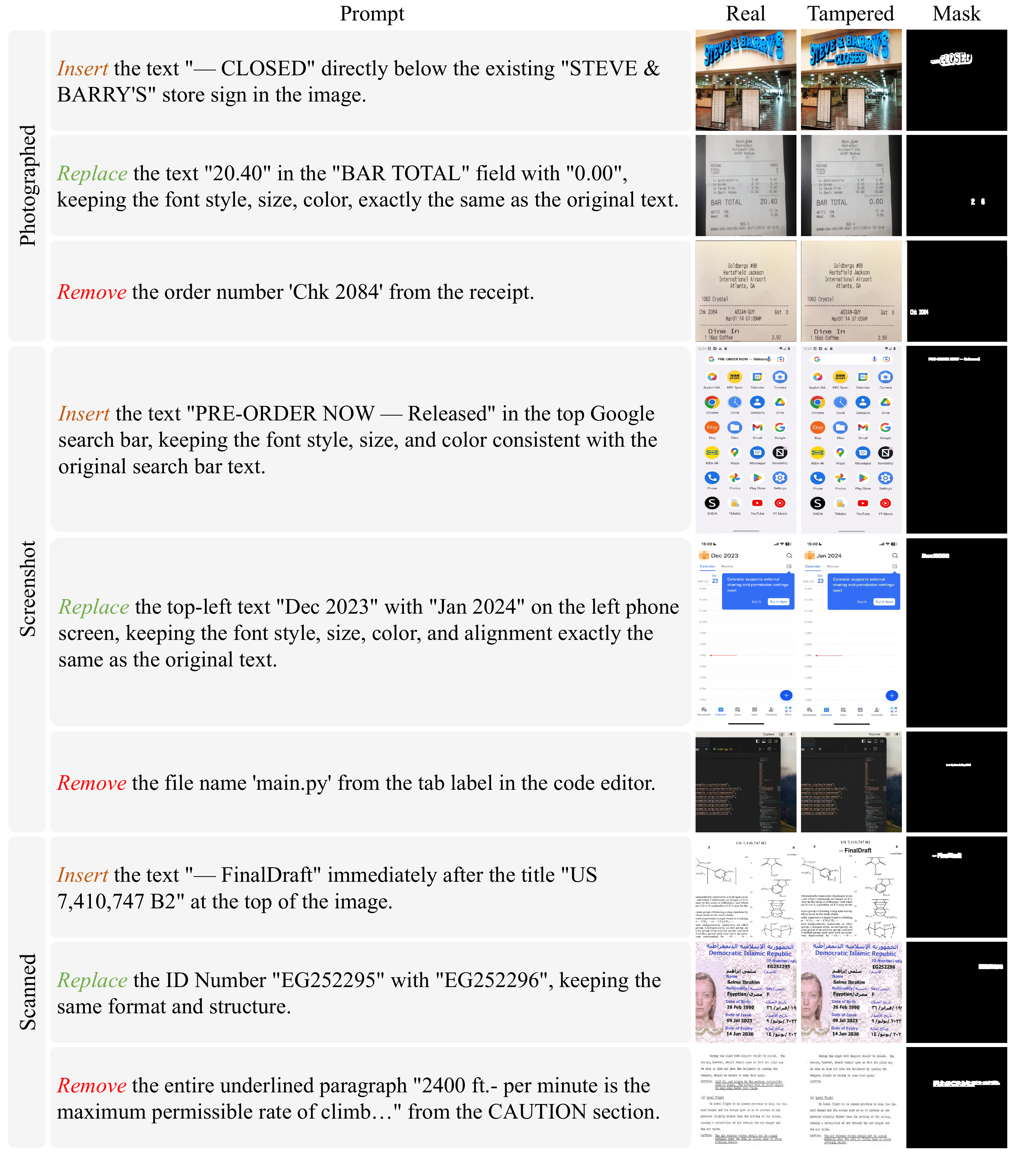}
\caption{Examples of MLLM-based editing on text images in MLLM-Edit. Each example shows the editing prompt, real image, tampered image, and corresponding tampering mask. The examples cover insertion, removal, and replacement operations across photographed images, screenshots, and scanned images.}
\label{fig:tampered_text_examples}
\end{figure}

Given a real image and a human-like editing instruction, we use MLLM-based image editors to generate the corresponding tampered image.
The editing instruction specifies a localized semantic modification, such as inserting a new object, removing an existing element, or replacing visual/textual content.
As shown in Figs.~\ref{fig:tampered_natural_examples} and~\ref{fig:tampered_text_examples}, the generated samples cover both natural and text images, with each tampered image paired with its original image and tampering mask.
For natural images, the edits mainly involve objects, attributes, or local scene elements.
For text images, the edits focus on semantically sensitive textual fields, such as dates, numbers, names, or interface elements.
This generation process enables MLLM-Edit to cover diverse editing targets and manipulation types under realistic prompt-driven editing scenarios.

\begin{table*}[!htbp]
\centering
\small
\setlength{\tabcolsep}{2.5pt}
\caption{Statistics of tampered images in MLLM-Edit.
Image-level scale includes all successfully generated tampered images for detection, while pixel-level scale denotes the subset with valid mask annotations for localization.
Each tampered image is paired with its corresponding original image.
For MLLM-Edit-v2 training, additional real images with the same scale are collected as negative samples.
The overall column reports the total image-level scale.}
\label{tab:mllm_edit_statistics}
\resizebox{\textwidth}{!}{
\begin{tabular}{lllrrrrrrr}
\toprule
\multirow{2}{*}{\textbf{Version}}
& \multirow{2}{*}{\textbf{Model Source}}
& \multirow{2}{*}{\textbf{Model}}
& \multicolumn{3}{c}{\textbf{Image-level Scale}}
& \multicolumn{3}{c}{\textbf{Pixel-level Scale}}
& \multirow{2}{*}{\textbf{Overall}} \\
\cmidrule(lr){4-6} \cmidrule(lr){7-9}
& & & Natural & Text & Total
& Natural & Text & Total & \\
\midrule

\multirow{18}{*}{MLLM-Edit-v1}
& \multirow{8}{*}{Open-source}
& Qwen-IEPlus~\cite{wu2025qwen}
& 1,250 & 1,250 & 2,500 & 1,186 & 1,109 & 2,295 & \multirow{18}{*}{44,286} \\
& & OmniGen-v2~\cite{wu2025omnigen2}
& 1,250 & 1,255 & 2,505 & 1,086 & 1,092 & 2,178 & \\
& & BAGEL~\cite{deng2025emerging}
& 1,249 & 1,255 & 2,504 & 1,105 & 1,100 & 2,205 & \\
& & FLUX.2-[klein]-Base-9B~\cite{flux2_klein_9b_2025}
& 1,248 & 1,254 & 2,502 & 1,161 & 1,010 & 2,171 & \\
& & Step1X-Edit-v1.2~\cite{liu2025step1x-edit}
& 1,250 & 1,253 & 2,503 & 1,227 & 1,069 & 2,296 & \\
& & LongCat-Image~\cite{team2025longcat}
& 1,249 & 1,255 & 2,504 & 1,222 & 1,089 & 2,311 & \\
& & GLM-Image~\cite{glm_image_2026}
& 1,247 & 1,250 & 2,497 & 365 & 1,038 & 1,403 & \\
& & JoyAI-Image-Edit~\cite{joyai_image_edit_2026}
& 1,250 & 1,252 & 2,502 & 1,241 & 1,113 & 2,354 & \\
\cmidrule(lr){2-9}
& \multirow{10}{*}{Closed-source}
& HunyuanImage-3.0~\cite{cao2025hunyuanimage}
& 1,233 & 1,205 & 2,438 & 1,128 & 1,035 & 2,163 & \\
& & Kling-Image-3.0~\cite{kling_image_3_2026}
& 1,230 & 1,247 & 2,477 & 1,071 & 813 & 1,884 & \\
& & Wan-2.6-Image~\cite{wan2_6_image_2026}
& 1,181 & 1,241 & 2,422 & 1,118 & 1,099 & 2,217 & \\
& & Vidu-Q2~\cite{vidu_q2_2025}
& 1,230 & 1,223 & 2,453 & 968 & 893 & 1,861 & \\
& & Seedream-4.5~\cite{seedream_4_5_2025}
& 1,244 & 1,245 & 2,489 & 1,051 & 705 & 1,756 & \\
& & Jimeng-4.6~\cite{jimeng_ai_2024}
& 1,244 & 1,234 & 2,478 & 1,096 & 905 & 2,001 & \\
& & GPT-Image-2\&1.5~\cite{gpt_image}
& 1,227 & 1,238 & 2,465 & 1,156 & 722 & 1,878 & \\
& & Grok-Imagine~\cite{grok_image}
& 1,221 & 1,252 & 2,473 & 1,135 & 1,076 & 2,211 & \\
& & Reve-V1~\cite{reve_v1_2025}
& 1,231 & 1,256 & 2,487 & 1,141 & 1,076 & 2,217 & \\
& & NanoBanana-Pro~\cite{gemini_3_pro_image_2025}
& 1,049 & 1,038 & 2,087 & 1,009 & 811 & 1,820 & \\
\midrule

\multirow{5}{*}{MLLM-Edit-v2}
& \multirow{5}{*}{Open-source}
& Qwen-IEPlus~\cite{wu2025qwen}
& 19,881 & 20,054 & 39,935 & 18,150 & 16,818 & 34,968 & \multirow{5}{*}{197,927} \\
& & FLUX.2-[klein]-Base-9B~\cite{flux2_klein_9b_2025}
& 19,664 & 19,979 & 39,643 & 18,527 & 18,488 & 37,015 & \\
& & Step1X-Edit-v1.2~\cite{liu2025step1x-edit}
& 19,848 & 20,054 & 39,902 & 13,835 & 12,510 & 26,345 & \\
& & LongCat-Image~\cite{team2025longcat}
& 19,873 & 20,049 & 39,922 & 15,880 & 13,666 & 29,546 & \\
& & JoyAI-Image-Edit~\cite{joyai_image_edit_2026}
& 19,948 & 18,577 & 38,525 & 16,912 & 16,795 & 33,707 & \\
\bottomrule
\end{tabular}
}
\end{table*}

\begin{table}[!htbp]
\centering
\small
\caption{Summary of real-image sources used in MLLM-Edit. The total column reports the number of collected real images from each source group across MLLM-Edit-v1 and MLLM-Edit-v2.}
\label{tab:real_image_sources}
\resizebox{0.88\linewidth}{!}{
\begin{tabular}{llllr}
\toprule
\textbf{Image Domain} 
& \textbf{Acquisition Type} 
& \textbf{Subtype} 
& \textbf{Source Datasets} 
& \textbf{\#Images} \\
\midrule
\multirow{6}{*}{Natural} 
& \multirow{6}{*}{-} 
& \multirow{6}{*}{General}
   & COCO~\cite{lin2014microsoft}, LSUN Church~\cite{yu2015lsun}
   & \multirow{6}{*}{250,000} \\
 & & & FFHQ~\cite{karras2019style}, ImageNet~\cite{krizhevsky2012imagenet} & \\
 & & & OpenImages~\cite{openimages}, Sun~\cite{xiao2010sun} & \\
 & & & AFHQ~\cite{wang2022detecting}, Chameleon~\cite{yansanity} & \\
 & & & LAION-Aestetics V2 6.5+~\cite{schuhmann2022laion} & \\
 & & & SEED-Data-Edit~\cite{ge2024seed} & \\
\midrule
\multirow{18}{*}{Text}
 & \multirow{5}{*}{Photographed}
   & \multirow{5}{*}{Receipts, IDs...}
   & WildReceipt~\cite{sun2021spatial},
   & \multirow{5}{*}{100,000} \\
 & & & ReceiptQA~\cite{abdalla2025receiptqa}, MIDV500~\cite{arlazarov2019midv}, & \\
 & & & Zzsptfp~\cite{baidu_aistudio_dataset}, Amaye15-Receipts~\cite{amaye15_receipts_dataset} & \\
 & & & FantasyID~\cite{korshunov2025fantasyid}, WildDoc~\cite{wang2025wilddoc} & \\
 & & & MLT~\cite{nayef2019icdar2019}, LSVT~\cite{sun2019icdar}, ArT~\cite{chng2019icdar2019} & \\
\cmidrule{2-5}
 & \multirow{11}{*}{Screenshot}
   & \multirow{2}{*}{Linux}
            & OS-Atlas~\cite{wuatlas}, Aria-UI~\cite{yang2025aria},
            & \multirow{2}{*}{7,800} \\
 & & & ScreenSpot-Pro~\cite{li2025screenspot} & \\
 & & \multirow{2}{*}{Mac}
            & OS-Atlas~\cite{wuatlas}, ScreenSpot-v2~\cite{cheng2024seeclick},
            & \multirow{2}{*}{1,700} \\
 & & & ScreenSpot-Pro~\cite{li2025screenspot} & \\
 & & \multirow{2}{*}{Windows}
            & OS-Atlas~\cite{wuatlas}, ScreenSpot-v2~\cite{cheng2024seeclick},
            & \multirow{2}{*}{37,650} \\
 & & & ScreenSpot-Pro~\cite{li2025screenspot} & \\
 & & \multirow{3}{*}{Android}
            & MobileViews~\cite{gao2024mobileviews}, Rico~\cite{li2020mapping},
            & \multirow{3}{*}{52,250} \\
 & & & AMEX~\cite{chai2025amex}, OS-Atlas~\cite{wuatlas}, & \\
 & & & ScreenSpot-v2~\cite{cheng2024seeclick} & \\
 & & iOS     & ScreenSpot-v2~\cite{cheng2024seeclick} & 200 \\
 & & Harmony & Harmony & 500 \\
\cmidrule{2-5}
 & \multirow{3}{*}{Scanned}
   & \multirow{3}{*}{Docs, Tables...}
   & RVL-CDIP~\cite{harley2015icdar},
   & \multirow{3}{*}{50,000} \\
 & & & DocLayNet-large~\cite{doclaynet2022}, & \\
 & & & FantasyID~\cite{korshunov2025fantasyid}, XFUND~\cite{xu2022xfund} & \\
\bottomrule
\end{tabular}
}
\end{table}

\subsubsection{Tampered Mask Annotation Details}
\label{subsubsec:mask_annotation_details}

Since MLLM-based editing may re-render both target and non-target regions, accurate mask annotation cannot be obtained by simple image differencing.
We therefore adopt a semi-automatic annotation pipeline, as summarized in Algorithm~\ref{alg:mask_annotation}.
It combines geometric alignment, difference estimation, multi-threshold candidate generation, morphological refinement, and human verification.

\begin{figure}[!t]
\centering
\begin{subfigure}{0.997\textwidth}
    \centering
    \includegraphics[width=\textwidth]{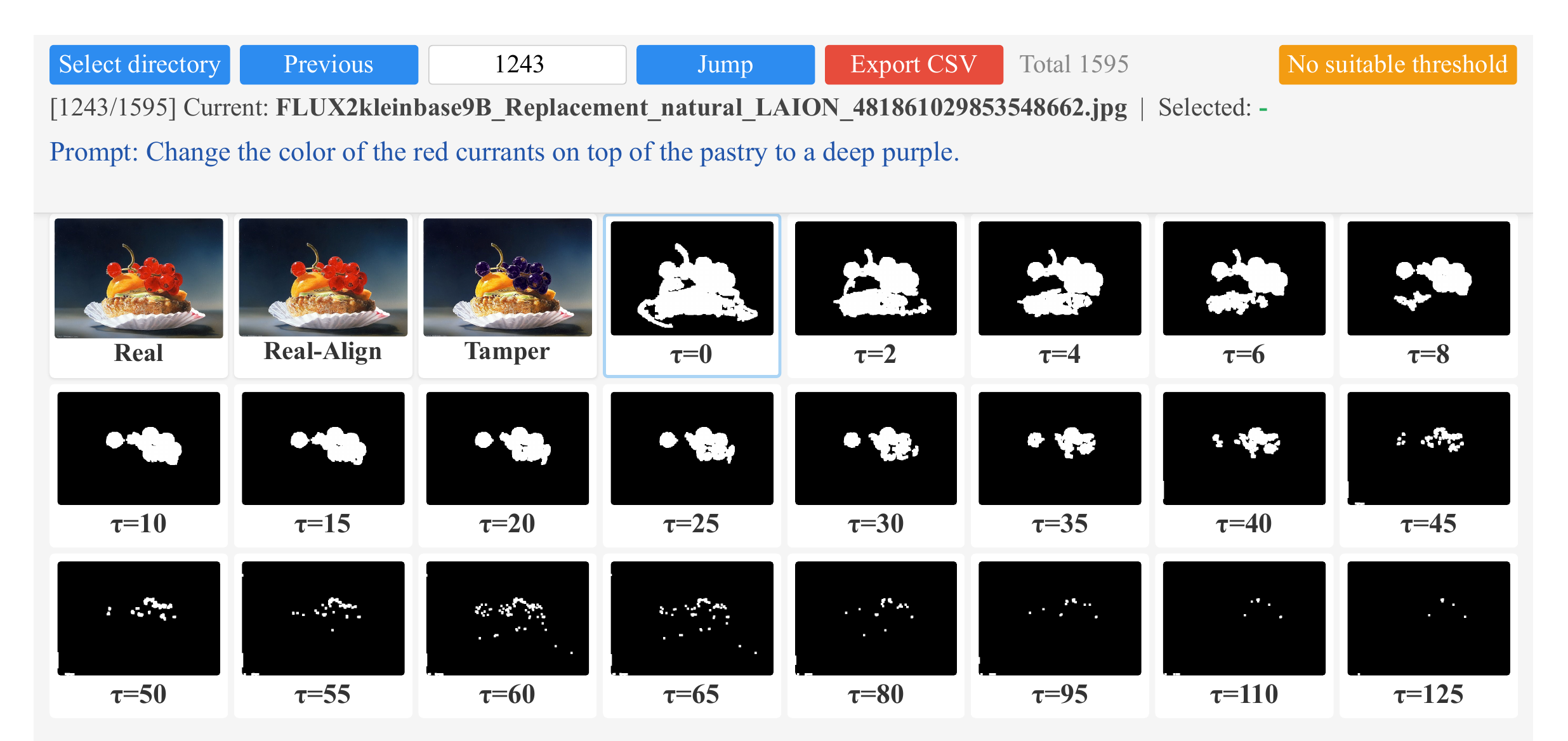}
    \caption{Successful mask selection for a localized color replacement.}
    \label{fig:mask_ano_success_natural}
\end{subfigure}
\vspace{2mm}

\begin{subfigure}{0.997\textwidth}
    \centering
    \includegraphics[width=\textwidth]{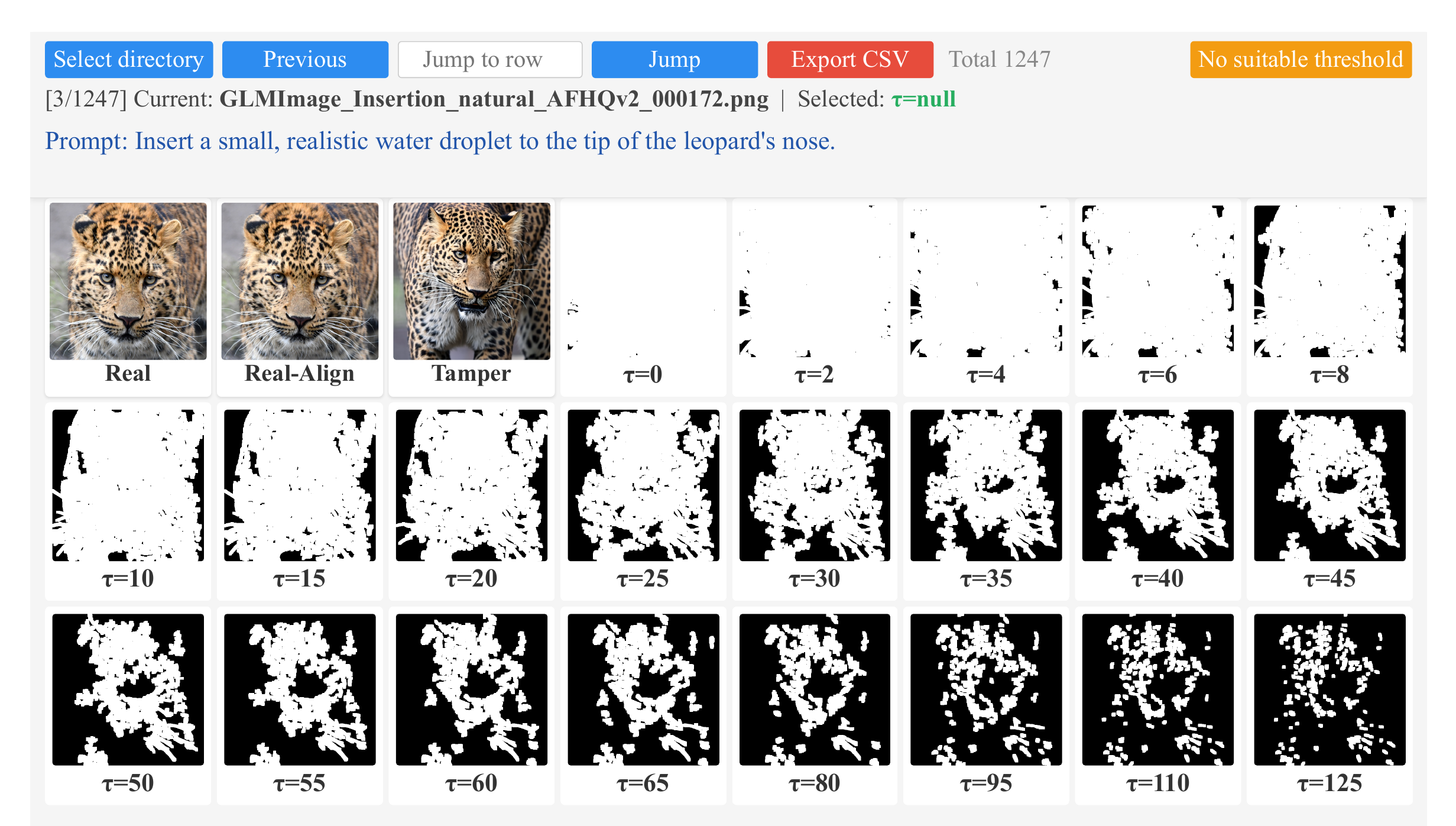}
    \caption{Failure case caused by severe global re-rendering and noisy difference responses.}
    \label{fig:mask_ano_failure_natural}
\end{subfigure}
\caption{Examples of the tampering mask annotation interface for natural image editing. The interface presents the real image, aligned image, tampered image, editing prompt, and multi-threshold candidate masks. Annotators select the best-matching mask or mark the sample as invalid when no suitable mask exists.}
\label{fig:natural_mask_annotation_interface}
\end{figure}

\begin{figure}[!t]
\centering

\begin{subfigure}{0.997\textwidth}
    \centering
    \includegraphics[width=\textwidth]{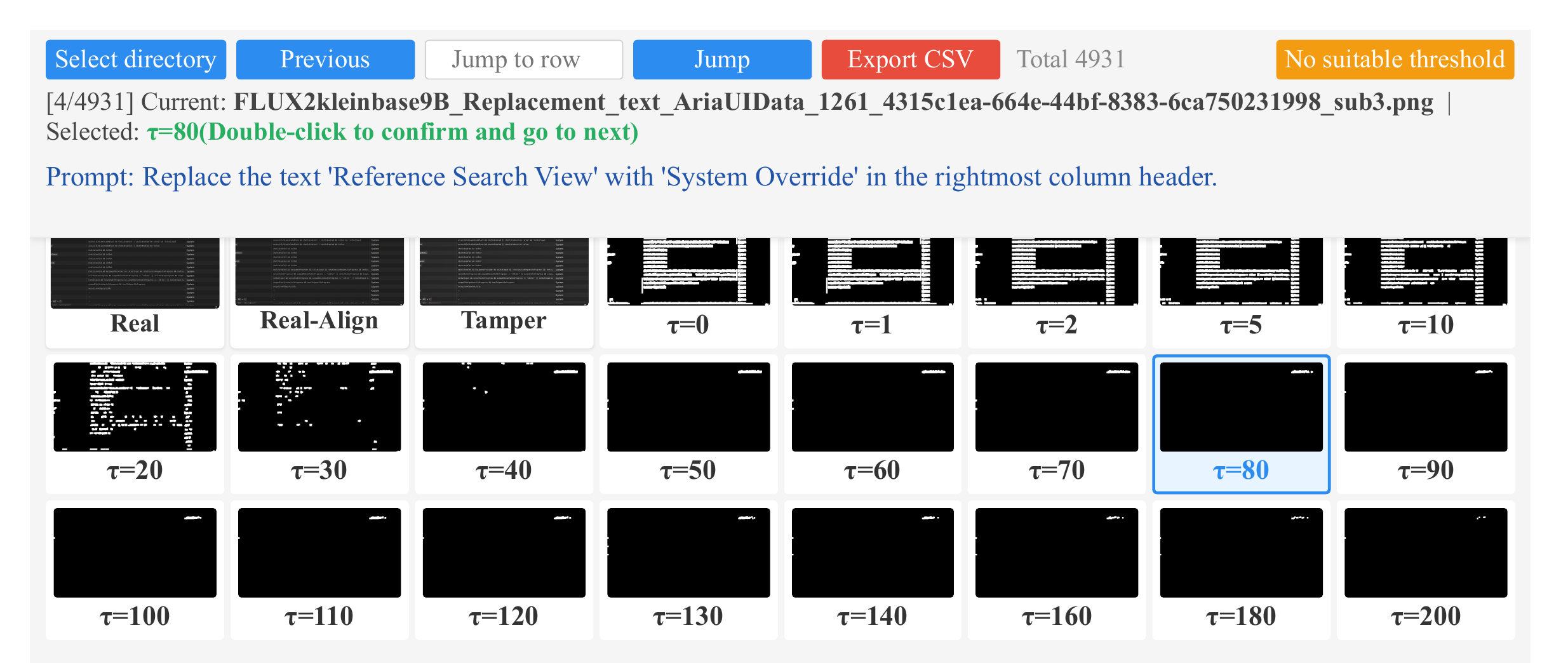}
    \caption{Successful mask selection for a localized text replacement.}
    \label{fig:mask_ano_success_text}
\end{subfigure}

\vspace{2mm}

\begin{subfigure}{0.997\textwidth}
    \centering
    \includegraphics[width=\textwidth]{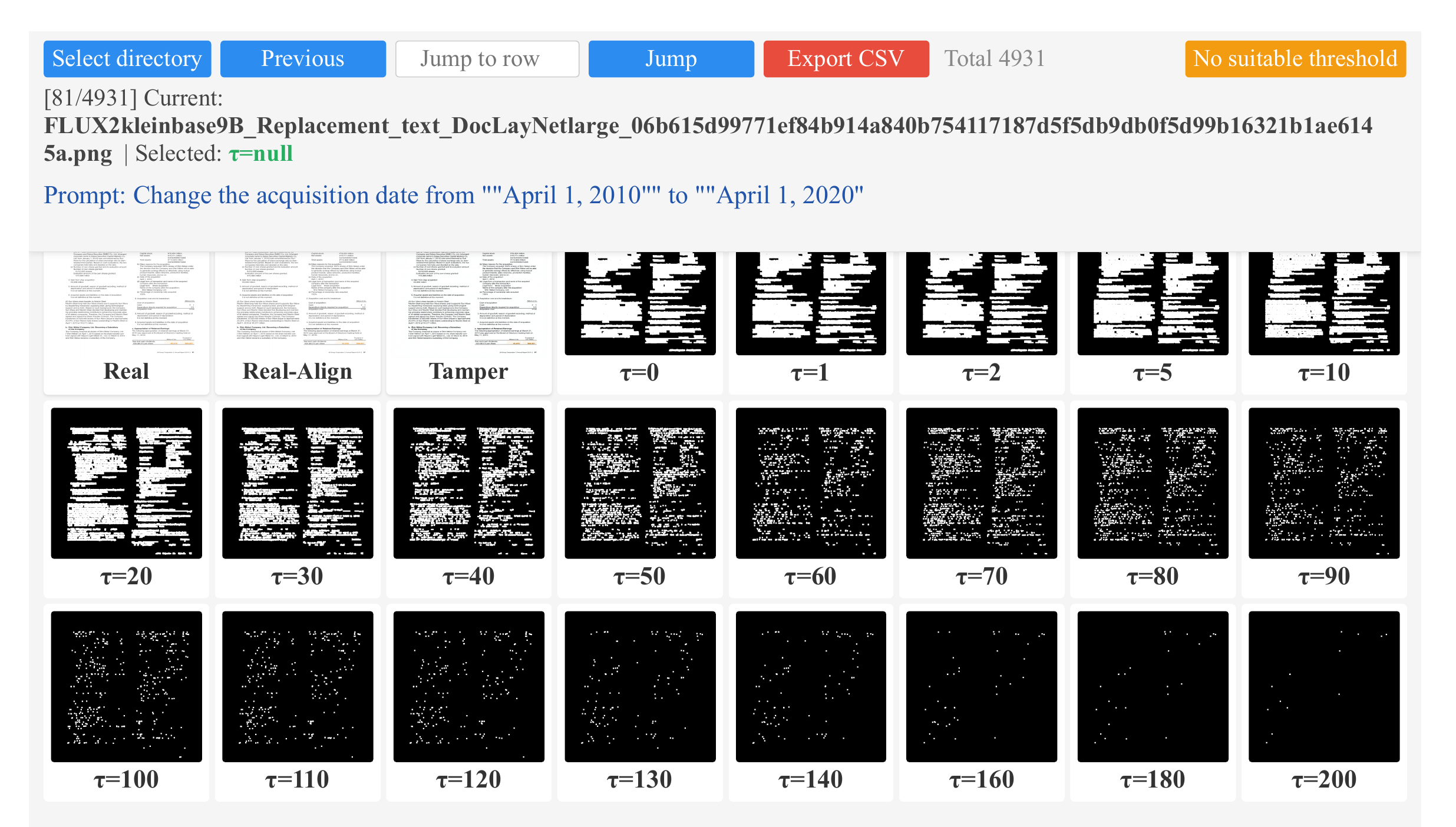}
    \caption{Failure case caused by noisy global differences and the absence of a suitable threshold.}
    \label{fig:mask_ano_failure_text}
\end{subfigure}
\caption{Examples of the tampering mask annotation interface for text image editing. Annotators select the best-matching mask from multi-threshold candidates or mark the sample as invalid when no suitable mask exists.}
\label{fig:text_mask_annotation_interface}
\end{figure}

Figures~\ref{fig:natural_mask_annotation_interface} and \ref{fig:text_mask_annotation_interface} illustrate our web-based annotation interface.
For each sample, annotators are shown the real image, aligned image, tampered image, editing prompt, and multiple candidate masks generated under different thresholds.
They select the candidate that best matches the prompt-specified modification region, or mark the sample as invalid if no suitable mask exists.
Representative failure cases are shown in Fig.~\ref{fig:natural_mask_annotation_interface}(b) and Fig.~\ref{fig:text_mask_annotation_interface}(b), including ambiguous edits, severe re-rendering, and unreliable alignment.
This process improves annotation reliability while filtering out samples whose tampering regions cannot be clearly determined.

\subsection{Dataset Construction Cost}
\label{app:construction_cost}

We report the practical image generation costs of MLLM-Edit, including computational resources for open-source editors and API expenses for closed-source editors.
\textbf{For open-source editors}, image generation was conducted using single-GPU inference on NVIDIA A100 80GB GPUs, with disjoint data subsets processed in parallel across multiple GPUs.
As shown in Table~\ref{tab:opensource_cost}, the eight open-source editors generated 217,944 tampered images, requiring approximately 4,930.5 aggregate GPU-hours, with a weighted average generation time of 81.4 seconds per image.
\textbf{For closed-source editors}, we report the number of generated images and the corresponding API costs.
As shown in Table~\ref{tab:closedsource_cost}, ten closed-source editors generated 24,269 tampered images at a total API cost of approximately \$801.01, corresponding to an average cost of \$0.0330 per image.

\begin{table}[t]
\centering
\caption{Image generation costs of open-source editors.}
\label{tab:opensource_cost}
\small
\resizebox{0.875\linewidth}{!}{
\begin{tabular}{lrrrrr}
\toprule
\textbf{Editor} & v1 Images & v2 Images & Total Images & Time/Image (s) & GPU-hours \\
\midrule
Qwen-IEPlus       & 2,500 & 39,935 & 42,435 & 122.7 & 1,446.3 \\
OmniGen-v2        & 2,505 & --     & 2,505  & 38.2  & 26.6 \\
BAGEL             & 2,504 & --     & 2,504  & 66.0  & 45.9 \\
FLUX.2            & 2,502 & 39,643 & 42,145 & 46.4  & 543.2 \\
Step1X-Edit       & 2,503 & 39,902 & 42,405 & 73.6  & 866.9 \\
LongCat-Image     & 2,504 & 39,922 & 42,426 & 31.4  & 370.0 \\
GLM-Image         & 2,497 & --     & 2,497  & 111.0 & 77.0 \\
JoyAI-Image-Edit  & 2,502 & 38,525 & 41,027 & 136.4 & 1,554.5 \\
\cellcolor{avggray}Total
& \cellcolor{avggray}20,017
& \cellcolor{avggray}197,927
& \cellcolor{avggray}217,944
& \cellcolor{avggray}81.4
& \cellcolor{avggray}4,930.5 \\
\bottomrule
\end{tabular}
}
\end{table}

\begin{table}[t]
\centering
\caption{API costs of closed-source editors.}
\label{tab:closedsource_cost}
\small
\resizebox{0.675\linewidth}{!}{
\begin{tabular}{lrrr}
\toprule
\textbf{Editor} & Images & Cost/Image (USD) & Total Cost (USD) \\
\midrule
HunyuanImage-3.0 & 2,438 & 0.0296 & 72.24 \\
Kling-Image-3.0  & 2,477 & 0.0309 & 76.48 \\
Wan-2.6-Image    & 2,422 & 0.0302 & 73.19 \\
Vidu-Q2          & 2,453 & 0.0301 & 73.90 \\
Seedream-4.5     & 2,489 & 0.0350 & 87.11 \\
Jimeng-4.6       & 2,478 & 0.0350 & 86.72 \\
GPT-Image-2/1.5  & 2,465 & 0.0218 & 53.73 \\
Grok-Imagine     & 2,473 & 0.0163 & 40.30 \\
Reve-V1          & 2,487 & 0.0296 & 73.55 \\
NanoBanana-Pro   & 2,087 & 0.0785 & 163.79 \\
\cellcolor{avggray}Total & \cellcolor{avggray}24,269 & \cellcolor{avggray}0.0330 &
\cellcolor{avggray}801.01 \\
\bottomrule
\end{tabular}
}
\end{table}

\section{Additional Experimental Results}
\subsection{Experimental Implementation Details}
All retraining experiments in Protocol~2 and Protocol~4 are conducted on NVIDIA A100 GPUs.
For each evaluated method, we follow its official code and training settings, except that the batch size is adjusted when necessary to fit GPU memory.
All models are trained for 30 epochs under the corresponding protocol.

\subsection{Fully Synthetic Evaluation (Protocol 3)}
\label{subsec:Protocol_3}
As shown in Table~\ref{tab:p3}, representative AI-generated image detectors achieve strong performance on fully synthetic benchmarks.
On AIGCDetect and GenImage, several recent methods obtain near-saturated average AUC scores, e.g., NPR, MLEP, AIDE, D3, CO-SPY, Effort, and GAPL achieve average AUCs close to or above 0.99 on at least one fully synthetic benchmark.
This indicates that these methods can effectively capture full-image generation artifacts when the entire image is synthesized by generative models.
However, their performance drops noticeably on MLLM-Edit-v1.
In particular, only MLEP achieves an average AUC above 0.90 on MLLM-Edit-v1, while most methods show substantial performance drops compared with their results on AIGCDetect or GenImage.
This gap suggests that fully synthetic image detectors do not directly generalize to MLLM-based editing.
Unlike fully synthetic images, MLLM-based forgeries are conditioned on real inputs and may re-synthesize both tampered and non-tampered regions.
Thus, global real/generated cues learned from fully synthetic data become less reliable, and generated traces no longer clearly correspond to actual tampered regions.
These results further support studying MLLM-based editing as a distinct forensic setting.

\begin{table*}[!t]
\centering
\small
\setlength\tabcolsep{0.5mm}
\caption{Detection performance under Protocol~3. Representative AI-generated image detectors trained for fully synthetic image detection are evaluated on fully synthetic benchmarks and MLLM-Edit-v1. Two representative generation types are reported for each fully synthetic benchmark: StyleGAN/StarGAN for AIGCDetect and SD v1.5/Wukong for GenImage. Results are reported as image-level F1/AUC.}
\label{tab:p3}
\resizebox{\textwidth}{!}{
\begin{tabular}{llccc ccc ccc}
\toprule
\multirow{2}{*}{\textbf{Methods}} 
& \multirow{2}{*}{\textbf{Venue}}
& \multicolumn{3}{c}{AIGCDetect}
& \multicolumn{3}{c}{GenImage}
& \multicolumn{3}{c}{MLLM-Edit-v1 (Ours)} \\
\cmidrule(lr){3-5} \cmidrule(lr){6-8} \cmidrule(lr){9-11}
& 
& StyleGAN & StarGAN & \textbf{Avg.}
& SD v1.5 & Wukong & \textbf{Avg.}
& Natural & Text & \textbf{Avg.} \\
\midrule
CNNSpot~\cite{wang2020cnn}  & CVPR\textsubscript{20}
& .674/.992 & .821/.971 & \cellcolor{avggray}.747/.981
& .010/.693 & .023/.645 & \cellcolor{avggray}.016/.669
& .099/.705 & .359/.668 & \cellcolor{avggray}.229/.687 \\

UnivFD~\cite{ojha2023towards} & CVPR\textsubscript{23}
& .754/.975 & .959/.993 & \cellcolor{avggray}.856/.984
& .447/.876 & .604/.918 & \cellcolor{avggray}.526/.897
& .368/.782 & .200/.570 & \cellcolor{avggray}.284/.676 \\

FreqNet~\cite{tan2024frequency} & AAAI\textsubscript{24}
& .889/.996 & .833/.998 & \cellcolor{avggray}.861/.997
& .546/.776 & .399/.701 & \cellcolor{avggray}.472/.739
& .536/.788 & .436/.748 & \cellcolor{avggray}.486/.768 \\

NPR~\cite{tan2024rethinking} & CVPR\textsubscript{24}
& .976/1.00 & .994/1.00 & \cellcolor{avggray}.985/1.00
& .821/.896 & .794/.854 & \cellcolor{avggray}.808/.875
& .826/.886 & .800/.903 & \cellcolor{avggray}.813/.895 \\

MLEP~\cite{yuanmlep} & NeurIPS\textsubscript{25}
& .996/1.00 & 1.00/1.00 & \cellcolor{avggray}.998/1.00
& .835/.928 & .831/.923 & \cellcolor{avggray}.833/.925
& .877/.923 & .898/.951 & \cellcolor{avggray}.888/.937 \\

AIDE~\cite{yansanity} & ICLR\textsubscript{25}
& .860/.956 & .892/.988 & \cellcolor{avggray}.876/.972
& .998/1.00 & .996/1.00 & \cellcolor{avggray}.997/1.00
& .757/.871 & .712/.819 & \cellcolor{avggray}.735/.845 \\

D3~\cite{yang2025d} & CVPR\textsubscript{25}
& .946/.987 & .956/.994 & \cellcolor{avggray}.951/.990
& .974/.997 & .971/.996 & \cellcolor{avggray}.973/.996
& .465/.659 & .333/.561 & \cellcolor{avggray}.399/.610 \\

CO-SPY~\cite{cheng2025co} & CVPR\textsubscript{25}
& .944/.998 & .994/1.00 & \cellcolor{avggray}.969/.999
& .846/.934 & .783/.906 & \cellcolor{avggray}.814/.920
& .766/.903 & .712/.865 & \cellcolor{avggray}.739/.884 \\

Effort~\cite{yan2025orthogonal} & ICML\textsubscript{25}
& .834/.953 & .872/.978 & \cellcolor{avggray}.853/.965
& .990/1.00 & .982/.998 & \cellcolor{avggray}.986/.999
& .680/.818 & .714/.776 & \cellcolor{avggray}.697/.797 \\

GAPL~\cite{qin2025Scaling} & CVPR\textsubscript{26}
& .982/1.00 & .971/.999 & \cellcolor{avggray}.977/1.00
& .979/.999 & .980/1.00 & \cellcolor{avggray}.979/.999
& .778/.889 & .809/.881 & \cellcolor{avggray}.794/.885 \\
\bottomrule
\end{tabular}
}
\end{table*}

\subsection{Fine-grained Generalization Analysis on MLLM-based Editing (Protocol 4)}

\subsubsection{Editor-specific Generalization}

Beyond the overall results under Protocol~4, we further evaluate editor-specific generalization on MLLM-Edit-v1.
Tables~\ref{tab:p4_fine_qwen} and~\ref{tab:p4_fine_flux} report the results when models are trained on Qwen-IEPlus and FLUX.2, respectively.
The results show that performance varies substantially across different MLLM-based editors.
Some editors, such as Qwen-IEPlus, JoyAI-Image-Edit, HunyuanImage 3.0, and Wan 2.6 Image, yield relatively strong detection performance, while others remain more challenging.
This indicates that different MLLM-based editors introduce heterogeneous forensic traces, making editor-level generalization non-trivial.
Comparing the two training sources, models trained on Qwen-IEPlus and FLUX.2 exhibit different generalization behaviors.
FLUX.2 training often leads to more stable detection performance across editors, whereas Qwen-IEPlus training achieves strong results on several sources but still shows editor-dependent fluctuations.
However, localization remains challenging under both settings, suggesting that pixel-level tampering cues learned from one MLLM editor do not necessarily transfer well to other editors.
We also observe a clear gap between detection and localization.
Although several models achieve high image-level AUC on many editors, their pixel-level F1 scores remain much lower.
This suggests that MLLM-based editing may introduce global or spatially diffused re-synthesis artifacts, which support image-level detection but are weakly aligned with the actual content modification regions.
Moreover, text images often show lower localization performance than natural images, indicating that structured layouts and fine-grained textual changes further increase the difficulty of MLLM-based forgery localization.

\subsubsection{Cross-image-type Generalization}
We further analyze the image-type dependency of MLLM-based forensic cues using the Qwen-IEPlus training subset under Protocol~4.
Specifically, we split the training data into natural and text images, train two representative models, MVSS-Net and Re-MTKD, on each image type separately, and evaluate them on the natural and text subsets of MLLM-Edit-v1.
As shown in Table~\ref{tab:p4_cross_image_type}, models generally show image-type-dependent behavior, suggesting that MLLM-based editing artifacts are affected by the underlying image type.
Training on natural images often yields stronger overall performance, while training on text images improves the results on the text subset but transfers less effectively to natural images.
This gap is more evident for localization, where text images remain challenging due to structured layouts and fine-grained textual modifications.
These results highlight the importance of image-type diversity in MLLM-based IFDL training.
\begin{table*}[!t]
\centering
\small
\setlength\tabcolsep{0.28mm}
\caption{Fine-grained editor-specific performance on MLLM-Edit-v1 under Protocol 4. Models are trained on the Qwen-IEPlus subset from MLLM-Edit-v2 and evaluated on natural and text images generated by different MLLM-based editors. Results are reported as image-level F1/AUC for detection and pixel-level F1/AUC for localization.}
\label{tab:p4_fine_qwen}
\resizebox{\textwidth}{!}{
\begin{tabular}{lccc ccc ccc ccc}
\toprule
\multirow{2}{*}{\textbf{MLLM Editor}}
& \multicolumn{3}{c}{MVSS-Net}
& \multicolumn{3}{c}{TruFor}
& \multicolumn{3}{c}{Re-MTKD}
& \multicolumn{3}{c}{Mesorch} \\
\cmidrule(lr){2-4} \cmidrule(lr){5-7} \cmidrule(lr){8-10} \cmidrule(lr){11-13}
& Natural & Text & \textbf{Avg.}
& Natural & Text & \textbf{Avg.}
& Natural & Text & \textbf{Avg.}
& Natural & Text & \textbf{Avg.} \\
\midrule
\multicolumn{13}{c}{\textit{Detection Performance}} \\

Qwen-IEPlus
& .889/.899 & .766/.804 & \cellcolor{avggray}.828/.852
& .913/.975 & .759/.957 & \cellcolor{avggray}.836/.966
& .982/.999 & .884/.982 & \cellcolor{avggray}.933/.991
& .925/.966 & .555/.674 & \cellcolor{avggray}.740/.820 \\
OmniGen-v2
& .674/.729 & .616/.718 & \cellcolor{avggray}.645/.723
& .667/.838 & .618/.921 & \cellcolor{avggray}.642/.880
& .538/.898 & .617/.888 & \cellcolor{avggray}.578/.893
& .656/.760 & .505/.656 & \cellcolor{avggray}.580/.708 \\
BAGEL
& .595/.684 & .682/.784 & \cellcolor{avggray}.639/.734
& .570/.766 & .593/.885 & \cellcolor{avggray}.581/.825
& .498/.894 & .678/.872 & \cellcolor{avggray}.588/.883
& .547/.693 & .405/.577 & \cellcolor{avggray}.476/.635 \\
FLUX.2
& .477/.585 & .493/.640 & \cellcolor{avggray}.485/.613
& .457/.735 & .594/.879 & \cellcolor{avggray}.526/.807
& .184/.740 & .600/.842 & \cellcolor{avggray}.392/.791
& .347/.594 & .334/.553 & \cellcolor{avggray}.340/.573 \\

Step1X-Edit v1.2
& .800/.819 & .627/.734 & \cellcolor{avggray}.713/.776
& .749/.873 & .577/.893 & \cellcolor{avggray}.663/.883
& .614/.916 & .623/.894 & \cellcolor{avggray}.619/.905
& .684/.789 & .457/.606 & \cellcolor{avggray}.571/.698 \\
LongCat Image
& .490/.616 & .548/.706 & \cellcolor{avggray}.519/.661
& .273/.580 & .435/.740 & \cellcolor{avggray}.354/.660
& .230/.754 & .442/.780 & \cellcolor{avggray}.336/.767
& .360/.591 & .257/.497 & \cellcolor{avggray}.308/.544 \\
GLM-Image
& .621/.713 & .708/.762 & \cellcolor{avggray}.664/.737
& .663/.826 & .677/.916 & \cellcolor{avggray}.670/.871
& .667/.868 & .788/.947 & \cellcolor{avggray}.727/.907
& .621/.729 & .548/.649 & \cellcolor{avggray}.584/.689 \\
JoyAI-Image-Edit
& .900/.905 & .776/.811 & \cellcolor{avggray}.838/.858
& .917/.977 & .775/.960 & \cellcolor{avggray}.846/.969
& .962/.998 & .918/.990 & \cellcolor{avggray}.940/.994
& .916/.957 & .599/.706 & \cellcolor{avggray}.757/.831 \\
HunyuanImage 3.0
& .831/.841 & .767/.824 & \cellcolor{avggray}.799/.833
& .734/.909 & .701/.923 & \cellcolor{avggray}.717/.916
& .938/.998 & .870/.980 & \cellcolor{avggray}.904/.989
& .845/.920 & .555/.675 & \cellcolor{avggray}.700/.798 \\
Kling Image 3.0
& .382/.462 & .433/.601 & \cellcolor{avggray}.407/.531
& .255/.671 & .389/.835 & \cellcolor{avggray}.322/.753
& .202/.855 & .502/.852 & \cellcolor{avggray}.352/.854
& .546/.722 & .332/.565 & \cellcolor{avggray}.439/.643 \\
Wan 2.6 Image
& .758/.787 & .710/.782 & \cellcolor{avggray}.734/.784
& .741/.880 & .678/.895 & \cellcolor{avggray}.710/.887
& .773/.929 & .706/.907 & \cellcolor{avggray}.740/.918
& .828/.881 & .502/.641 & \cellcolor{avggray}.665/.761 \\
Vidu Q2
& .773/.792 & .723/.793 & \cellcolor{avggray}.748/.792
& .690/.896 & .670/.936 & \cellcolor{avggray}.680/.916
& .760/.973 & .721/.933 & \cellcolor{avggray}.740/.953
& .829/.905 & .520/.638 & \cellcolor{avggray}.674/.771 \\
Seedream 4.5
& .437/.555 & .613/.714 & \cellcolor{avggray}.525/.635
& .141/.519 & .209/.682 & \cellcolor{avggray}.175/.601
& .155/.713 & .220/.738 & \cellcolor{avggray}.187/.726
& .563/.736 & .477/.619 & \cellcolor{avggray}.520/.677 \\
Jimeng 4.6
& .696/.744 & .663/.773 & \cellcolor{avggray}.679/.758
& .452/.731 & .400/.831 & \cellcolor{avggray}.426/.781
& .291/.819 & .181/.701 & \cellcolor{avggray}.236/.760
& .671/.792 & .467/.600 & \cellcolor{avggray}.569/.696 \\
GPT Image 2\&1.5
& .357/.486 & .435/.570 & \cellcolor{avggray}.396/.528
& .266/.619 & .232/.746 & \cellcolor{avggray}.249/.682
& .097/.731 & .304/.736 & \cellcolor{avggray}.200/.733
& .275/.584 & .327/.527 & \cellcolor{avggray}.301/.556 \\
Grok Imagine
& .303/.412 & .440/.592 & \cellcolor{avggray}.371/.502
& .289/.679 & .511/.874 & \cellcolor{avggray}.400/.777
& .234/.830 & .556/.871 & \cellcolor{avggray}.395/.851
& .418/.650 & .295/.539 & \cellcolor{avggray}.356/.595 \\
Reve V1
& .572/.606 & .596/.698 & \cellcolor{avggray}.584/.652
& .450/.738 & .549/.907 & \cellcolor{avggray}.500/.823
& .272/.809 & .540/.874 & \cellcolor{avggray}.406/.841
& .540/.705 & .454/.633 & \cellcolor{avggray}.497/.669 \\
Nano Banana Pro
& .663/.688 & .730/.780 & \cellcolor{avggray}.696/.734
& .473/.771 & .599/.906 & \cellcolor{avggray}.536/.838
& .353/.875 & .449/.800 & \cellcolor{avggray}.401/.837
& .689/.802 & .523/.635 & \cellcolor{avggray}.606/.718 \\

\midrule
\multicolumn{13}{c}{\textit{Localization Performance}} \\

Qwen-IEPlus
& .511/.811 & .173/.714 & \cellcolor{avggray}.342/.762
& .510/.886 & .221/.836 & \cellcolor{avggray}.365/.861
& .640/.921 & .249/.864 & \cellcolor{avggray}.444/.893
& .514/.905 & .142/.846 & \cellcolor{avggray}.328/.875 \\
OmniGen-v2
& .258/.612 & .123/.505 & \cellcolor{avggray}.191/.559
& .363/.841 & .142/.690 & \cellcolor{avggray}.253/.765
& .269/.807 & .148/.639 & \cellcolor{avggray}.209/.723
& .238/.840 & .086/.664 & \cellcolor{avggray}.162/.752 \\
BAGEL
& .205/.567 & .151/.645 & \cellcolor{avggray}.178/.606
& .335/.841 & .147/.843 & \cellcolor{avggray}.241/.842
& .241/.793 & .165/.794 & \cellcolor{avggray}.203/.793
& .189/.827 & .070/.848 & \cellcolor{avggray}.129/.837 \\
FLUX.2
& .122/.535 & .074/.584 & \cellcolor{avggray}.098/.560
& .204/.765 & .116/.799 & \cellcolor{avggray}.160/.782
& .071/.713 & .083/.766 & \cellcolor{avggray}.077/.740
& .088/.754 & .037/.803 & \cellcolor{avggray}.062/.779 \\
Step1X-Edit v1.2
& .257/.668 & .116/.629 & \cellcolor{avggray}.187/.649
& .304/.812 & .133/.838 & \cellcolor{avggray}.219/.825
& .255/.788 & .132/.795 & \cellcolor{avggray}.193/.791
& .227/.819 & .062/.851 & \cellcolor{avggray}.145/.835 \\
LongCat Image
& .127/.538 & .100/.590 & \cellcolor{avggray}.114/.564
& .179/.785 & .112/.840 & \cellcolor{avggray}.146/.813
& .101/.701 & .087/.753 & \cellcolor{avggray}.094/.727
& .109/.787 & .034/.844 & \cellcolor{avggray}.071/.815 \\
GLM-Image
& .140/.522 & .089/.603 & \cellcolor{avggray}.114/.562
& .124/.732 & .072/.788 & \cellcolor{avggray}.098/.760
& .160/.681 & .116/.718 & \cellcolor{avggray}.138/.699
& .094/.740 & .044/.796 & \cellcolor{avggray}.069/.768 \\
JoyAI-Image-Edit
& .498/.831 & .203/.703 & \cellcolor{avggray}.351/.767
& .511/.898 & .222/.873 & \cellcolor{avggray}.366/.885
& .598/.912 & .297/.867 & \cellcolor{avggray}.448/.889
& .507/.908 & .162/.879 & \cellcolor{avggray}.335/.893 \\
HunyuanImage 3.0
& .249/.694 & .098/.664 & \cellcolor{avggray}.174/.679
& .258/.800 & .100/.799 & \cellcolor{avggray}.179/.800
& .340/.820 & .137/.783 & \cellcolor{avggray}.238/.801
& .243/.818 & .056/.788 & \cellcolor{avggray}.150/.803 \\
Kling Image 3.0
& .065/.567 & .061/.590 & \cellcolor{avggray}.063/.578
& .145/.751 & .115/.826 & \cellcolor{avggray}.130/.788
& .067/.732 & .065/.768 & \cellcolor{avggray}.066/.750
& .104/.770 & .038/.835 & \cellcolor{avggray}.071/.802 \\
Wan 2.6 Image
& .383/.734 & .168/.663 & \cellcolor{avggray}.276/.698
& .438/.884 & .162/.845 & \cellcolor{avggray}.300/.864
& .481/.890 & .199/.822 & \cellcolor{avggray}.340/.856
& .435/.898 & .110/.852 & \cellcolor{avggray}.272/.875 \\
Vidu Q2
& .194/.656 & .103/.648 & \cellcolor{avggray}.148/.652
& .222/.771 & .124/.818 & \cellcolor{avggray}.173/.794
& .225/.745 & .114/.783 & \cellcolor{avggray}.169/.764
& .210/.784 & .056/.818 & \cellcolor{avggray}.133/.801 \\
Seedream 4.5
& .111/.557 & .146/.641 & \cellcolor{avggray}.128/.599
& .136/.767 & .138/.837 & \cellcolor{avggray}.137/.802
& .070/.710 & .079/.772 & \cellcolor{avggray}.074/.741
& .148/.781 & .106/.848 & \cellcolor{avggray}.127/.814 \\
Jimeng 4.6
& .199/.647 & .090/.665 & \cellcolor{avggray}.144/.656
& .234/.831 & .111/.813 & \cellcolor{avggray}.172/.822
& .137/.783 & .041/.799 & \cellcolor{avggray}.089/.791
& .030/.682 & .068/.830 & \cellcolor{avggray}.049/.756 \\
GPT Image 2\&1.5
& .061/.527 & .044/.541 & \cellcolor{avggray}.052/.534
& .059/.672 & .047/.729 & \cellcolor{avggray}.053/.701
& .021/.642 & .055/.683 & \cellcolor{avggray}.038/.662
& .030/.682 & .041/.773 & \cellcolor{avggray}.036/.728 \\
Grok Imagine
& .062/.532 & .039/.587 & \cellcolor{avggray}.050/.559
& .181/.767 & .081/.796 & \cellcolor{avggray}.131/.782
& .076/.740 & .061/.782 & \cellcolor{avggray}.069/.761
& .097/.772 & .023/.810 & \cellcolor{avggray}.060/.791 \\
Reve V1
& .127/.570 & .087/.571 & \cellcolor{avggray}.107/.571
& .188/.738 & .098/.755 & \cellcolor{avggray}.143/.747
& .085/.695 & .089/.683 & \cellcolor{avggray}.087/.689
& .114/.752 & .049/.755 & \cellcolor{avggray}.081/.754 \\
Nano Banana Pro
& .195/.624 & .126/.681 & \cellcolor{avggray}.161/.652
& .221/.773 & .131/.815 & \cellcolor{avggray}.176/.794
& .161/.768 & .090/.767 & \cellcolor{avggray}.126/.767
& .199/.787 & .074/.825 & \cellcolor{avggray}.136/.806 \\

\bottomrule
\end{tabular}
}
\end{table*}

\begin{table*}[!htbp]
\centering
\small
\setlength\tabcolsep{0.28mm}
\caption{Fine-grained editor-specific performance on MLLM-Edit-v1 under Protocol 4. Models are trained on the FLUX.2 subset from MLLM-Edit-v2 and evaluated on natural and text images generated by different MLLM-based editors. Results are reported as image-level F1/AUC for detection and pixel-level F1/AUC for localization.}
\label{tab:p4_fine_flux}
\resizebox{\textwidth}{!}{
\begin{tabular}{lccc ccc ccc ccc}
\toprule
\multirow{2}{*}{\textbf{MLLM Editor}}
& \multicolumn{3}{c}{MVSS-Net}
& \multicolumn{3}{c}{TruFor}
& \multicolumn{3}{c}{Re-MTKD}
& \multicolumn{3}{c}{Mesorch} \\
\cmidrule(lr){2-4} \cmidrule(lr){5-7} \cmidrule(lr){8-10} \cmidrule(lr){11-13}
& Natural & Text & \textbf{Avg.}
& Natural & Text & \textbf{Avg.}
& Natural & Text & \textbf{Avg.}
& Natural & Text & \textbf{Avg.} \\
\midrule
\multicolumn{13}{c}{\textit{Detection Performance}} \\

Qwen-IEPlus
& .693/.736 & .778/.815 & \cellcolor{avggray}.736/.776
& .904/.975 & .877/.964 & \cellcolor{avggray}.891/.969
& .979/.996 & .899/.979 & \cellcolor{avggray}.939/.988
& .738/.798 & .563/.609 & \cellcolor{avggray}.651/.704 \\
OmniGen-v2
& .640/.698 & .761/.809 & \cellcolor{avggray}.700/.754
& .813/.896 & .831/.935 & \cellcolor{avggray}.822/.915
& .965/.996 & .834/.960 & \cellcolor{avggray}.899/.978
& .739/.793 & .632/.681 & \cellcolor{avggray}.685/.737 \\
BAGEL
& .589/.657 & .750/.798 & \cellcolor{avggray}.670/.727
& .772/.872 & .812/.910 & \cellcolor{avggray}.792/.891
& .923/.988 & .849/.968 & \cellcolor{avggray}.886/.978
& .688/.787 & .541/.600 & \cellcolor{avggray}.615/.668 \\
FLUX.2
& .717/.757 & .768/.806 & \cellcolor{avggray}.743/.782
& .830/.908 & .848/.932 & \cellcolor{avggray}.839/.920
& .983/.997 & .896/.982 & \cellcolor{avggray}.939/.990
& .732/.783 & .572/.609 & \cellcolor{avggray}.652/.696 \\
Step1X-Edit v1.2
& .664/.726 & .684/.753 & \cellcolor{avggray}.674/.739
& .853/.932 & .791/.912 & \cellcolor{avggray}.822/.923
& .959/.995 & .841/.966 & \cellcolor{avggray}.900/.980
& .701/.755 & .543/.579 & \cellcolor{avggray}.622/.667 \\
LongCat Image
& .645/.702 & .727/.770 & \cellcolor{avggray}.686/.736
& .497/.680 & .741/.874 & \cellcolor{avggray}.619/.777
& .802/.974 & .740/.944 & \cellcolor{avggray}.771/.959
& .675/.740 & .529/.580 & \cellcolor{avggray}.602/.660 \\
GLM-Image
& .687/.712 & .765/.805 & \cellcolor{avggray}.726/.758
& .826/.896 & .826/.928 & \cellcolor{avggray}.826/.912
& .872/.970 & .775/.950 & \cellcolor{avggray}.823/.960
& .648/.695 & .592/.625 & \cellcolor{avggray}.620/.660 \\
JoyAI-Image-Edit
& .773/.801 & .801/.833 & \cellcolor{avggray}.787/.817
& .919/.988 & .887/.960 & \cellcolor{avggray}.903/.974
& .986/.999 & .922/.990 & \cellcolor{avggray}.954/.994
& .770/.831 & .591/.640 & \cellcolor{avggray}.681/.736 \\
HunyuanImage 3.0
& .662/.720 & .779/.812 & \cellcolor{avggray}.720/.766
& .896/.962 & .841/.933 & \cellcolor{avggray}.869/.947
& .977/.997 & .885/.978 & \cellcolor{avggray}.931/.988
& .701/.754 & .588/.623 & \cellcolor{avggray}.645/.689 \\
Kling Image 3.0
& .771/.799 & .702/.751 & \cellcolor{avggray}.737/.775
& .892/.951 & .808/.938 & \cellcolor{avggray}.850/.943
& .993/.990 & .621/.925 & \cellcolor{avggray}.757/.958
& .700/.741 & .592/.623 & \cellcolor{avggray}.646/.682 \\
Wan 2.6 Image
& .596/.662 & .747/.779 & \cellcolor{avggray}.672/.720
& .865/.945 & .832/.932 & \cellcolor{avggray}.849/.938
& .946/.993 & .858/.973 & \cellcolor{avggray}.902/.983
& .695/.752 & .567/.606 & \cellcolor{avggray}.631/.679 \\
Vidu Q2
& .802/.821 & .796/.828 & \cellcolor{avggray}.799/.825
& .893/.958 & .870/.945 & \cellcolor{avggray}.881/.951
& .927/.987 & .872/.979 & \cellcolor{avggray}.900/.983
& .749/.800 & .575/.614 & \cellcolor{avggray}.662/.707 \\
Seedream 4.5
& .558/.647 & .739/.776 & \cellcolor{avggray}.648/.711
& .667/.837 & .678/.906 & \cellcolor{avggray}.672/.871
& .229/.737 & .131/.658 & \cellcolor{avggray}.180/.697
& .613/.670 & .599/.635 & \cellcolor{avggray}.606/.652 \\
Jimeng 4.6
& .595/.665 & .743/.796 & \cellcolor{avggray}.669/.730
& .742/.869 & .684/.912 & \cellcolor{avggray}.713/.891
& .324/.814 & .100/.702 & \cellcolor{avggray}.212/.758
& .654/.716 & .553/.590 & \cellcolor{avggray}.604/.653 \\
GPT Image 2\&1.5
& .544/.638 & .565/.654 & \cellcolor{avggray}.555/.646
& .716/.844 & .576/.815 & \cellcolor{avggray}.646/.830
& .601/.933 & .567/.886 & \cellcolor{avggray}.584/.909
& .543/.610 & .553/.590 & \cellcolor{avggray}.548/.600 \\
Grok Imagine
& .687/.733 & .709/.765 & \cellcolor{avggray}.698/.749
& .866/.939 & .818/.930 & \cellcolor{avggray}.842/.934
& .790/.970 & .696/.948 & \cellcolor{avggray}.743/.959
& .633/.681 & .505/.564 & \cellcolor{avggray}.569/.623 \\
Reve V1
& .741/.780 & .744/.789 & \cellcolor{avggray}.743/.784
& .846/.929 & .789/.919 & \cellcolor{avggray}.818/.924
& .860/.982 & .793/.957 & \cellcolor{avggray}.827/.969
& .650/.705 & .589/.623 & \cellcolor{avggray}.619/.664 \\
Nano Banana Pro
& .590/.663 & .781/.809 & \cellcolor{avggray}.686/.736
& .862/.938 & .895/.962 & \cellcolor{avggray}.879/.950
& .637/.925 & .364/.753 & \cellcolor{avggray}.500/.839
& .620/.671 & .598/.614 & \cellcolor{avggray}.609/.643 \\

\midrule
\multicolumn{13}{c}{\textit{Localization Performance}} \\

Qwen-IEPlus
& .271/.696 & .124/.715 & \cellcolor{avggray}.198/.706
& .516/.883 & .219/.849 & \cellcolor{avggray}.367/.866
& .433/.829 & .198/.847 & \cellcolor{avggray}.315/.838
& .327/.829 & .102/.843 & \cellcolor{avggray}.214/.836 \\
OmniGen-v2
& .270/.691 & .186/.557 & \cellcolor{avggray}.228/.629
& .320/.824 & .120/.685 & \cellcolor{avggray}.220/.755
& .471/.928 & .212/.620 & \cellcolor{avggray}.342/.724
& .360/.842 & .110/.665 & \cellcolor{avggray}.235/.753 \\
BAGEL
& .229/.677 & .202/.701 & \cellcolor{avggray}.215/.689
& .270/.816 & .141/.843 & \cellcolor{avggray}.205/.829
& .428/.825 & .269/.830 & \cellcolor{avggray}.349/.827
& .313/.841 & .102/.850 & \cellcolor{avggray}.208/.845 \\
FLUX.2
& .272/.719 & .133/.725 & \cellcolor{avggray}.202/.722
& .150/.736 & .104/.802 & \cellcolor{avggray}.127/.769
& .475/.869 & .209/.848 & \cellcolor{avggray}.342/.859
& .327/.849 & .106/.842 & \cellcolor{avggray}.216/.846 \\
Step1X-Edit v1.2
& .195/.658 & .144/.674 & \cellcolor{avggray}.169/.666
& .270/.794 & .120/.841 & \cellcolor{avggray}.195/.817
& .316/.779 & .251/.829 & \cellcolor{avggray}.283/.804
& .224/.789 & .082/.846 & \cellcolor{avggray}.153/.817 \\
LongCat Image
& .236/.668 & .183/.692 & \cellcolor{avggray}.210/.680
& .109/.751 & .097/.837 & \cellcolor{avggray}.103/.794
& .277/.764 & .197/.811 & \cellcolor{avggray}.237/.787
& .239/.807 & .094/.838 & \cellcolor{avggray}.161/.822 \\
GLM-Image
& .202/.692 & .188/.652 & \cellcolor{avggray}.195/.672
& .147/.724 & .071/.790 & \cellcolor{avggray}.109/.757
& .214/.684 & .172/.756 & \cellcolor{avggray}.193/.720
& .127/.711 & .061/.776 & \cellcolor{avggray}.094/.743 \\
JoyAI-Image-Edit
& .322/.747 & .241/.750 & \cellcolor{avggray}.281/.749
& .513/.888 & .232/.879 & \cellcolor{avggray}.372/.883
& .447/.854 & .318/.881 & \cellcolor{avggray}.382/.867
& .360/.851 & .142/.875 & \cellcolor{avggray}.251/.863 \\
HunyuanImage 3.0
& .158/.645 & .119/.705 & \cellcolor{avggray}.138/.675
& .262/.784 & .099/.804 & \cellcolor{avggray}.181/.794
& .275/.776 & .161/.798 & \cellcolor{avggray}.218/.787
& .184/.782 & .062/.795 & \cellcolor{avggray}.123/.788 \\
Kling Image 3.0
& .219/.691 & .109/.674 & \cellcolor{avggray}.164/.682
& .105/.738 & .101/.823 & \cellcolor{avggray}.104/.780
& .214/.760 & .127/.829 & \cellcolor{avggray}.171/.794
& .152/.767 & .090/.837 & \cellcolor{avggray}.116/.802 \\
Wan 2.6 Image
& .194/.664 & .199/.717 & \cellcolor{avggray}.196/.691
& .409/.866 & .157/.858 & \cellcolor{avggray}.283/.862
& .391/.841 & .264/.840 & \cellcolor{avggray}.328/.840
& .298/.841 & .112/.842 & \cellcolor{avggray}.205/.841 \\
Vidu Q2
& .253/.701 & .111/.696 & \cellcolor{avggray}.182/.698
& .222/.764 & .127/.820 & \cellcolor{avggray}.174/.792
& .267/.752 & .158/.817 & \cellcolor{avggray}.213/.784
& .198/.768 & .076/.821 & \cellcolor{avggray}.137/.794 \\
Seedream 4.5
& .134/.634 & .183/.724 & \cellcolor{avggray}.158/.674
& .063/.714 & .085/.817 & \cellcolor{avggray}.074/.765
& .064/.671 & .039/.751 & \cellcolor{avggray}.051/.711
& .145/.754 & .156/.845 & \cellcolor{avggray}.150/.800 \\
Jimeng 4.6
& .126/.620 & .082/.699 & \cellcolor{avggray}.104/.659
& .168/.806 & .093/.816 & \cellcolor{avggray}.131/.811
& .120/.737 & .031/.771 & \cellcolor{avggray}.075/.754
& .193/.812 & .078/.830 & \cellcolor{avggray}.136/.821 \\
GPT Image 2 \& 1.5
& .113/.580 & .114/.587 & \cellcolor{avggray}.113/.584
& .060/.652 & .036/.723 & \cellcolor{avggray}.048/.687
& .064/.653 & .101/.719 & \cellcolor{avggray}.083/.686
& .060/.663 & .051/.749 & \cellcolor{avggray}.055/.706 \\
Grok Imagine
& .171/.665 & .084/.671 & \cellcolor{avggray}.128/.668
& .133/.737 & .074/.802 & \cellcolor{avggray}.103/.769
& .196/.755 & .104/.812 & \cellcolor{avggray}.150/.783
& .156/.769 & .053/.821 & \cellcolor{avggray}.105/.795 \\
Reve V1
& .206/.646 & .164/.622 & \cellcolor{avggray}.185/.634
& .136/.727 & .087/.751 & \cellcolor{avggray}.111/.739
& .214/.737 & .198/.731 & \cellcolor{avggray}.198/.734
& .154/.753 & .072/.743 & \cellcolor{avggray}.113/.748 \\
Nano Banana Pro
& .148/.627 & .141/.690 & \cellcolor{avggray}.145/.659
& .182/.764 & .119/.818 & \cellcolor{avggray}.151/.791
& .154/.727 & .066/.759 & \cellcolor{avggray}.110/.743
& .150/.747 & .088/.826 & \cellcolor{avggray}.119/.787 \\

\bottomrule
\end{tabular}
}
\end{table*}

\subsubsection{Cross-tampering-type Generalization}
As shown in Table~\ref{tab:p4_cross_tampering_type}, different tampering types exhibit distinct generalization behaviors.
For detection, models trained on removal and replacement generally achieve stronger average performance than those trained on insertion, indicating that these operations may introduce more detectable image-level re-synthesis traces.
For localization, replacement achieves the best overall performance, and insertion also obtains relatively strong results when evaluated on insertion samples.
A possible reason is that insertion and replacement preserve an explicit edited foreground or semantic target in the tampered image, making the modified region more visually traceable.
In contrast, removal often eliminates the target object and re-synthesizes the background, which may weaken the correspondence between semantic modification and pixel-level traces, making localization less transferable.
Moreover, the performance on open-source editors is consistently higher than that on closed-source editors.
This suggests that forensic cues learned from the Qwen-IEPlus training subset transfer more easily to other open-source editors, while closed-source editors may introduce different or more visually consistent re-synthesis patterns.
These results highlight the importance of distinguishing insertion, removal, and replacement, as these operations cover different semantic editing behaviors and expose different levels of detection and localization difficulty.

\subsection{Reliability Analysis of Mask Annotations}
\label{app:mask_reliability}

To assess the reliability of the pixel-level annotations in MLLM-Edit, we conduct three complementary analyses: inter-annotator agreement on an independently annotated subset, validation of our annotation pipeline against official ground-truth masks, and localization evaluation using manually drawn masks. Together, these analyses examine annotation consistency, annotation accuracy, and whether annotation noise can explain the observed localization degradation.

\subsubsection{Inter-Annotator Agreement}
\label{app:inter_annotator}

We independently double-annotated a subset of 2,500 Qwen-IEPlus images from MLLM-Edit-v1, comprising 1,250 natural images and 1,250 text images. An additional annotator independently processed the subset using the same semi-automatic annotation pipeline and annotation guidelines, without access to the released masks or original annotation decisions. 
Following the predefined quality-control criteria, the additional annotator retained 1,109 natural images and 1,125 text images. We then evaluated inter-annotator agreement on samples retained by both annotators.

As shown in Table~\ref{tab:inter_annotator}, the two annotation sets achieve an overall mean per-image F1 of 0.968 and IoU of 0.958. Agreement is consistently high for both natural and text images, with F1 scores of 0.956 and 0.979, respectively. Moreover, the median per-image F1 and IoU are both 1.00 in both domains, indicating that at least half of the samples achieve perfect agreement between the two independent annotations. These results demonstrate high inter-annotator consistency in the generated masks.

\begin{table*}[!htbp]
\centering
\small
\caption{Cross-image-type generalization under MLLM-based editing training. Models are trained on natural or text images from MLLM-based editing data and evaluated on the natural and text subsets of MLLM-Edit-v1. Results are reported as image-level F1/AUC for detection and pixel-level F1/AUC for localization.}
\label{tab:p4_cross_image_type}
\resizebox{0.925\linewidth}{!}{
\begin{tabular}{llccc ccc}
\toprule
\multirow{2}{*}{\textbf{Methods}} 
& \multirow{2}{*}{\textbf{Train Image Type}}
& \multicolumn{3}{c}{Detection Performance}
& \multicolumn{3}{c}{Localization Performance} \\
\cmidrule(lr){3-5} \cmidrule(lr){6-8}
& & Natural & Text & \textbf{Avg.}
& Natural & Text & \textbf{Avg.} \\
\midrule

\multirow{2}{*}{MVSS-Net~\cite{dong2022mvss}}
& Natural
& .673/.772 & .634/.572 & \cellcolor{avggray}.653/.672
& .238/.659 & .091/.553 & \cellcolor{avggray}.165/.606 \\
& Text
& .295/.581 & .624/.774 & \cellcolor{avggray}.460/.677
& .043/.514 & .106/.597 & \cellcolor{avggray}.075/.555 \\
\midrule

\multirow{2}{*}{Re-MTKD~\cite{yu2025reinforced}}
& Natural
& .534/.908 & .523/.675 & \cellcolor{avggray}.529/.791
& .240/.705 & .092/.546 & \cellcolor{avggray}.166/.625 \\
& Text
& .431/.781 & .571/.768 & \cellcolor{avggray}.501/.774
& .070/.673 & .128/.745 & \cellcolor{avggray}.099/.709 \\

\bottomrule
\end{tabular}
}
\end{table*}
\begin{table*}[!htbp]
\centering
\small
\setlength\tabcolsep{0.9mm}
\caption{Cross-tampering-type generalization under MLLM-based editing training. MVSS-Net is trained on insertion, removal, or replacement samples from the Qwen-IEPlus subset under Protocol~4 and evaluated on open-source and closed-source MLLM-based editors in MLLM-Edit-v1. Results are reported as image-level F1/AUC for detection and pixel-level F1/AUC for localization.}
\label{tab:p4_cross_tampering_type}
\resizebox{0.95\linewidth}{!}{
\begin{tabular}{lcccc cccc}
\toprule
\multirow{2}{*}{\textbf{Train Tampering Type}}
& \multicolumn{4}{c}{Open-source}
& \multicolumn{4}{c}{Closed-source} \\
\cmidrule(lr){2-5} \cmidrule(lr){6-9}
& Insertion & Removal & Replacement & \textbf{Avg.}
& Insertion & Removal & Replacement & \textbf{Avg.} \\
\midrule
\multicolumn{9}{c}{\textit{Detection Performance}} \\

Insertion
& .698/.772 & .458/.626 & .603/.709 & \cellcolor{avggray}.586/.702
& .599/.692 & .385/.551 & .462/.605 & \cellcolor{avggray}.482/.616 \\
Removal
& .714/.745 & .796/.810 & .744/.766 & \cellcolor{avggray}.752/.774
& .524/.578 & .666/.688 & .578/.618 & \cellcolor{avggray}.589/.628 \\
Replacement
& .741/.766 & .715/.738 & .765/.784 & \cellcolor{avggray}.740/.763
& .612/.632 & .574/.613 & .657/.659 & \cellcolor{avggray}.614/.635 \\

\midrule
\multicolumn{9}{c}{\textit{Localization Performance}} \\

Insertion
& .262/.664 & .042/.523 & .129/.597 & \cellcolor{avggray}.144/.595
& .176/.617 & .035/.525 & .080/.569 & \cellcolor{avggray}.097/.570 \\
Removal
& .104/.577 & .259/.674 & .146/.578 & \cellcolor{avggray}.170/.610
& .064/.563 & .182/.622 & .090/.559 & \cellcolor{avggray}.112/.581 \\
Replacement
& .237/.710 & .170/.620 & .320/.734 & \cellcolor{avggray}.242/.688
& .173/.658 & .106/.577 & .209/.668 & \cellcolor{avggray}.163/.634 \\

\bottomrule
\end{tabular}
}
\end{table*}

\subsubsection{Validation Against Ground-Truth Masks}
\label{app:mask_gt_validation}

We further evaluate the accuracy of our semi-automatic annotation pipeline using AutoSplice and CocoGlide, two mask-guided editing datasets in which predefined masks specify the target editing regions and serve as pixel-level ground-truth annotations. Following the same annotation procedure used to construct MLLM-Edit, annotators manually selected the final masks from generated candidates without access to these ground-truth masks. The selected masks were then compared with the original editing masks.

As reported in Table~\ref{tab:mask_gt_validation}, our annotation pipeline achieves mean per-image F1 scores of 0.926 and 0.932 on AutoSplice and CocoGlide, respectively, with corresponding precision scores of 0.959 and 0.991. These results provide quantitative evidence that the annotation pipeline can accurately identify the target editing regions while introducing relatively few false-positive annotations.

\subsubsection{Impact of Annotation Noise on Localization}
\label{app:annotation_noise_localization}

To further assess localization performance under reliable pixel-level annotations, we construct an independently hand-annotated validation subset containing 100 natural images, including 50 edited by FLUX.2 and 50 by HunyuanImage 3.0. The subset covers three representative editing operations: insertion, removal, and replacement. We select samples with clearly identifiable manipulation boundaries and sufficiently large edited regions to facilitate accurate manual annotation. The manipulation masks are manually delineated using X-AnyLabeling~\cite{wang2023xanylabeling}.

We evaluate four representative IFDL methods, namely MVSS-Net, TruFor, Re-MTKD, and Mesorch, using their official checkpoints without additional training. For comparison, we also report their localization performance on CASIAv1 and AutoSplice. All images are resized to $512 \times 512$ during evaluation.
As shown in Table~\ref{tab:handdrawn_localization}, all four methods achieve substantially lower localization F1 scores on the FLUX.2 and HunyuanImage 3.0 subsets than on the traditional and mask-guided editing benchmarks. Even with manually annotated masks and clearly defined manipulation boundaries, the localization F1 scores do not exceed 0.270 across all evaluated methods. These results further highlight the challenges of localizing MLLM-based edits, even under reliable annotation conditions.

\section{Limitations.}
MLLM-Edit focuses on prompt-driven image editing with current MLLM-based editors.
Although it covers diverse editing models, image sources, and tampering types, future editors may introduce new behaviors beyond the current benchmark, such as stronger global re-rendering or more complex multi-step editing.
Therefore, MLLM-Edit should be viewed as an initial benchmark for studying MLLM-based image forgery detection and localization, rather than an exhaustive coverage of all future editing paradigms.

Mask annotation is another limitation.
Unlike traditional editing, MLLM-based editing may re-render both target and non-target regions for visual consistency, making pixel-level mask annotation inherently ambiguous.
We mitigate this issue through semi-automatic annotation and human verification, but subtle edits, boundary regions, and non-target re-synthesis may still introduce annotation noise.
Future work can further extend MLLM-Edit to more recent editors, richer prompts, and video-based MLLM editing.

\begin{table}[!t]
\centering
\small
\setlength{\tabcolsep}{4pt}
\caption{Inter-annotator agreement on an independently double-annotated subset of MLLM-Edit-v1.}
\label{tab:inter_annotator}
\begin{tabular}{lcccc}
\toprule
\textbf{Domain} &
Mean F1 &
Mean IoU &
Median F1 &
Median IoU \\
\midrule
Natural & .956 & .945 & 1.00 & 1.00 \\
Text & .979 & .970 & 1.00 & 1.00 \\
\cellcolor{avggray}Macro Avg. & \cellcolor{avggray}.968 & \cellcolor{avggray}.958 & \cellcolor{avggray}1.00 & \cellcolor{avggray}1.00 \\
\bottomrule
\end{tabular}
\end{table}

\begin{table}[!t]
\centering
\small
\setlength{\tabcolsep}{5pt}
\caption{Validation of the semi-automatic annotation pipeline against official pixel-level ground-truth masks.}
\label{tab:mask_gt_validation}
\begin{tabular}{lcc}
\toprule
\textbf{Dataset} & Mean F1 & Mean Precision \\
\midrule
AutoSplice & .926 & .959 \\
CocoGlide & .932 & .991 \\
\bottomrule
\end{tabular}
\end{table}

\begin{table}[!t]
\centering
\small
\setlength{\tabcolsep}{4pt}
\caption{Localization F1 on the independently hand-drawn subset, compared with traditional and mask-guided editing benchmarks. All methods are evaluated using official checkpoints without additional training.}
\label{tab:handdrawn_localization}
\resizebox{0.875\linewidth}{!}{
\begin{tabular}{llcccc}
\toprule
\multirow{2}{*}{\textbf{Method}} &
\multirow{2}{*}{\textbf{Venue}} &
Traditional Editing &
Mask-guided Editing &
\multicolumn{2}{c}{MLLM-Edit-v1 (Ours)} \\
\cmidrule(lr){3-3}
\cmidrule(lr){4-4}
\cmidrule(lr){5-6}
& & CASIAv1 & AutoSplice & FLUX.2 & HunyuanImage \\
\midrule
MVSS-Net~\cite{dong2022mvss} & ICCV\textsubscript{21} & .548 & .336 & .100 & .044 \\
TruFor~\cite{guillaro2023trufor}   & CVPR\textsubscript{23} & .670 & .570 & .218 & .270 \\
Re-MTKD~\cite{yu2025reinforced}  & AAAI\textsubscript{25} & .510 & .764 & .167 & .256 \\
Mesorch~\cite{zhu2025mesoscopic}  & AAAI\textsubscript{25} & .840 & .372 & .219 & .260 \\
\bottomrule
\end{tabular}
}
\end{table}

\begin{algorithm}
\caption{Semi-Automatic Tampering Mask Annotation}
\small
\label{alg:mask_annotation}
\begin{algorithmic}[1]
\Require Real image $x_i$, tampered image $\tilde{x}_i$
\Require Threshold set $\mathcal{T}$, where
\Statex \hspace{\algorithmicindent} $\mathcal{T}_{\text{natural}} = \{0,2,4,6,8,10,15,20,25,30,35,40,45,50,55,60,65,80,95,110,125\}$
\Statex \hspace{\algorithmicindent} $\mathcal{T}_{\text{text}} = \{0,1,2,5,10,20,30,40,50,60,70,80,90,100,110,120,130,140,160,180,200\}$
\Ensure Selected tampering mask $y_i$
\Statex
\Statex \textbf{// Stage 1: Geometric Alignment}
\State Estimate homography $H_i$ via SIFT feature matching and RANSAC
\If{$H_i$ is valid}
    \State $x_i^a \leftarrow \mathcal{W}(x_i;\, H_i)$ \Comment{Warp real image}
    \State Detect dark border pixels along image boundary of $x_i^a$
    \State Flood-fill from border seeds to identify border artifact region $\mathcal{B}$
    \If{$|\mathcal{B}| / (h \times w) \leq 0.10$}
        \State Dilate $\mathcal{B}$ with $5\times5$ kernel; replace pixels: $x_i^a[\mathcal{B}] \leftarrow x_i[\mathcal{B}]$
    \EndIf
\Else
    \State $x_i^a \leftarrow x_i$ \Comment{Fallback: use original}
\EndIf
\Statex
\Statex \textbf{// Stage 2: Difference Estimation}
\State $d_i \leftarrow |\tilde{x}_i - x_i^a|$ \Comment{Pixel-level absolute difference}
\State $d_i \leftarrow d_i^2 / 255$ \Comment{Square enhancement}
\State $d_i \leftarrow (d_i - \min d_i) / (\max d_i - \min d_i) \times 255$ \Comment{Min-max stretch}
\Statex
\Statex \textbf{// Stage 3: Multi-Threshold Refinement}
\For{each $\tau_k \in \mathcal{T}$}
    \State $\hat{y} \leftarrow \mathbb{I}(d_i > \tau_k)$ \Comment{Binary thresholding}
    \State $\hat{y} \leftarrow \textsc{MorphClose}(\hat{y},\; 5\times5)$ \Comment{Hole filling}
    \State Compute connected components $\{C_j\}$ of $\hat{y}$
    \State $A_{\max} \leftarrow \max_j |C_j|$
    \State $\hat{y} \leftarrow \hat{y} \setminus \{C_j \mid |C_j| < 0.02 \cdot A_{\max}\}$ \Comment{Small component removal}
    \State $\hat{y}_i^{(k)} \leftarrow \textsc{Dilate}(\hat{y},\; 9\times9)$ \Comment{Boundary expansion}
\EndFor
\Statex \quad $\Rightarrow$ above four steps instantiate $\mathcal{R}(\cdot)$ in Eq.~(5)
\Statex
\Statex \textbf{// Stage 4: Human Verification}
\State Present $x_i$, $\tilde{x}_i$, prompt $p_i$, and $\{\hat{y}_i^{(k)}\}_{\tau_k \in \mathcal{T}}$ to annotator
\State $\tau^* \leftarrow \textsc{HumanSelect}\bigl(\{\hat{y}_i^{(k)}\}\bigr)$ \Comment{Select best-matching mask}
\If{no suitable $\tau^*$ \textbf{or} edit is failed / ambiguous / severely distorted}
    \State \textbf{discard} sample
\Else
    \State $y_i \leftarrow \hat{y}_i^{(\tau^*)}$
\EndIf
\State \Return $y_i$
\end{algorithmic}
\end{algorithm}

\end{document}